%% file: preprint.tex
\documentclass[11pt]{article}

\usepackage[T1]{fontenc}
\usepackage[margin=1in]{geometry}
\usepackage{amsmath,amssymb,amsthm}
\usepackage{booktabs}
\usepackage[tableposition=top]{caption}
\usepackage{algorithm}
\usepackage{algpseudocode}
\usepackage[round]{natbib}
\usepackage[colorlinks,allcolors=blue]{hyperref}
\usepackage{authblk}
\usepackage{graphicx}

\newtheorem{theorem}{Theorem}
\newtheorem{lemma}[theorem]{Lemma}

\newtheorem{proposition}[theorem]{Proposition}
\theoremstyle{definition}
\newtheorem{definition}[theorem]{Definition}

\newenvironment{keywords}{\par\noindent\small\centering\textbf{Keywords:}\ }{\par}

\title{\fontsize{14pt}{15pt}\textbf{The Price of Noise in Online Imitation Learning}}

\author{Donghoon Lee, Hyeonwoo Gil, Shinjin Kang}
\affil{\textit{Hongik University, Republic of Korea}}
\date{}

\begin{document}
\maketitle
\input{section/0_abstract}
\tableofcontents

\newpage
\input{section/1_introduction}
\input{section/2_related_work}
\input{section/3_problem_and_algorithm}
\input{section/4_comparison}
\input{section/5_optimal_rates}
\input{section/6_conclusion}

\bibliographystyle{plainnat}
\bibliography{main}

\newpage
\appendix
\input{section/appendix_notation}
\input{section/appendix_proofs}

\end{document}

%% file: section/0_abstract.tex
\begin{abstract}
An expert can teach by example even if it makes mistakes.
In online imitation learning, the learner attempts the task and asks the expert what to do in every situation it reaches.
We let each answer come from a known corruption distribution with probability $\eta$ and ask how many episodes the learner needs to match the trajectories of the clean expert.
Known guarantees grow with $H^2$ for the horizon $H$ or with the number $|\Pi|$ of candidate policies.
Does the cost come from frequent mistakes or from long tasks?
Up to constant factors, the optimal number of episodes for a squared Hellinger error $\varepsilon$ is $\log|\Pi|/\varepsilon$ times the price of noise $(1-\eta+\eta\min(\kappa,H/\varepsilon))/(1-\eta)^2$, where $\kappa$ bounds how much more often the noise plays an action than the candidates do.
A single algorithm attains this number, in expectation and with high probability.
Neither the error rate nor the horizon sets the price alone.
Mistakes on actions that candidates rarely play are expensive, and the horizon matters only when such mistakes hide small differences at many steps.
The main tool is a comparison inequality for stochastic policies judged on each other's trajectories.
Measured in reward, the price contains $H$ instead of $H/\varepsilon$.
\end{abstract}

\begin{keywords}
imitation learning, noisy experts, sample complexity, minimax rates
\end{keywords}

%% file: section/1_introduction.tex
\section{Introduction}
\label{sec:introduction}

Learning from a stronger model is now a standard way to build capable models, but every model makes mistakes.
A learner that imitates a model sees the intended behavior only through actions that are sometimes wrong.
The intended behavior shows in many actions, so enough actions still reveal the intended behavior despite the mistakes.
Mistakes raise the cost of learning but do not make learning impossible.
From demonstrations alone, this cost can grow exponentially with the horizon, the number of steps of the task \citep{sriraman2026behavior}.
Online imitation learning avoids this growth.
The learner tries the task, and the imitated model, the expert, gives an action, which we call a label, for each situation that the learner reaches \citep{ross2011reduction}, as when a large language model trains a smaller one \citep{agarwal2024onpolicy}.

We count the cost in episodes, the attempts at the task.
An episode gives labels only where the learner goes, and two obstacles limit what the learner can infer from them.
First, the learner chooses among the candidate policies of a policy class $\Pi$.
Testing the candidates in separate episodes multiplies the cost by $|\Pi|$ \citep[Theorem~16]{sriraman2026behavior}, and sharing episodes means judging each candidate in situations that others reach.
Second, a label that disagrees with a candidate says little, because the expert may be wrong, so mistakes can hide small differences at each of the many steps of a long task.
With shared episodes, the known bound grows with the square of the horizon $H$ \citep[Theorem~8]{sriraman2026behavior}.
Can the candidates share episodes without paying for the horizon, and is an imperfect expert expensive because it makes mistakes often or because the task is long?

\paragraph{Our answer.}
In our model, the noisy expert follows the expert policy $\pi^\star$ with probability $1-\eta$ and a known corruption distribution otherwise, and $\kappa$ bounds how much more often the noise plays an action than the candidates do.
The error $\varepsilon$ of the learner is the squared Hellinger distance between the distributions of its episodes and those of $\pi^\star$.
Without mistakes, the candidates can share episodes, and of order $\log|\Pi|/\varepsilon$ episodes suffice for any horizon.
Mistakes multiply this number by the price of noise, which depends on what the mistakes can hide rather than on their frequency or on the horizon alone.

\begin{theorem}[Price of noise, informal]
\label{thm:informal}
In the worst case, the number of episodes that a learner needs for the error $\varepsilon$ is, up to constant factors,
\[
  \underbrace{\frac{\log|\Pi|}{\varepsilon}}_{\text{without noise}}
  \cdot
  \underbrace{\frac{1-\eta+\eta\,\min(\kappa,\,H/\varepsilon)}{(1-\eta)^2}}_{\text{price of noise}} .
\]
\end{theorem}
Rare mistakes can therefore cost more than frequent ones.
An expert that is wrong in one action out of a hundred can cost more episodes than one that is wrong in every second action, if its mistakes fall on actions that the candidates rarely play.
A label with such an action is probably a mistake and tells the learner little, even when the expert means it.
The horizon matters only through the steps where mistakes hide small differences, and not at all if $\kappa\le H/\varepsilon$ or if the expert makes no mistakes.

\paragraph{Contributions.}
\begin{itemize}
  \item We prove \textbf{a comparison inequality for stochastic policies} (Section~\ref{sec:comparison}).
  If two policies agree with the expert in each other's episodes, both are close to the expert over the whole task, with a constant independent of $H$.
  \item We determine \textbf{the price of noise} up to constant factors for every $\eta$, $H$, $|\Pi|$, and $\kappa$, and one algorithm achieves it (Section~\ref{sec:rates}).
  The number of episodes is linear in $H$ for arbitrary noise, independent of $H$ for bounded $\kappa$, and logarithmic in $|\Pi|$.
  \item We determine \textbf{the price in reward}, where the error is the largest loss in expected reward over all rewards that may depend on the output.
  It contains $H$ in place of $H/\varepsilon$, and the same algorithm achieves it (Section~\ref{sec:reward}).
\end{itemize}

%% file: section/2_related_work.tex
\section{Related Work}
\label{sec:related}

\paragraph{Long tasks.}
Errors of an imitating policy can take it to situations that the expert never visits, and the errors can then add up along an episode.
For tabular problems with a reward in $[0,1]$ at every step, the error of behavior cloning grows with the square of the horizon, and no learner avoids this growth in the worst case, even one that queries a deterministic expert during its own episodes \citep{rajaraman2020toward}.
Knowing the transitions lowers the growth \citep{rajaraman2020toward,rajaraman2021provably}.
Online imitation learning reduces the problem to online learning on the situations that the learner visits \citep{ross2011reduction}.
If the policy class contains the expert, behavior cloning with the logarithmic loss reaches a squared Hellinger distance of order $\log|\Pi|/n$ between the distributions of trajectories after $n$ demonstrations, for every horizon \citep[Proposition~2.1]{foster2024behavior}.
When the policy class misses the expert, the horizon matters again.
Next-token prediction can then lose a factor that grows with the horizon against the best policy in the class, and avoiding this loss is computationally hard for autoregressive linear models \citep{rohatgi2025computational}.
In the Kullback--Leibler divergence between distributions of whole sequences, the approximation factor does not depend on the horizon, whereas the estimation error can grow linearly with it \citep{xu2026autoregressive}.
Interactive algorithms also have guarantees for classes that miss the expert \citep{li2024agnostic}, and with such classes online interaction can beat demonstrations already for tasks with one step \citep{zhang2026when}.
We study an expert in the class that makes mistakes.

\paragraph{Experts that make mistakes.}
Mistakes of the expert raise the question of what the learner should imitate.
One target is the action that the noisy expert plays most often, with guarantees that depend on a margin of this action and on the horizon \citep{sekhari2023selective}.
Another target is the expert policy, which the noisy expert follows with probability $1-\eta$ while a known corruption distribution acts otherwise \citep{sriraman2026behavior}.
We study the second target.
In both models, learning from demonstrations alone can need a number of examples that grows exponentially with the horizon, and interaction avoids this growth \citep{sekhari2023selective,sriraman2026behavior}.
Table~\ref{tab:comparison} collects the known numbers of episodes for online learning.
For arbitrary noise, the known upper and lower bounds differ by a factor of $H$.
Under $\kappa$-domination, where $\kappa$ bounds how much more often the noise plays an action than the candidates do, the known bounds without $H$ grow linearly with $|\Pi|$.
Theorem~\ref{thm:characterization} gives the rate up to constant factors for all $\eta$ and $\kappa$, linear in $H$ for arbitrary noise and free of $H$ under $\kappa$-domination, with $\log|\Pi|$ in both cases.
This resolves the two questions that \citet[Appendix~A.1]{sriraman2026behavior} leave open.

\begin{table}[t]
  \centering
  \small
  \renewcommand{\arraystretch}{1.9}
  \setlength{\tabcolsep}{3pt}
  \begin{tabular}{@{}llll@{}}
    \toprule
    Noise & Result & Episodes & Bound \\
    \midrule
    arbitrary
      & \citet{sriraman2026behavior}, Thm.~8
      & $\dfrac{H^2\log|\Pi|}{(1-\eta)^2\varepsilon^2}$
      & upper (expectation) \\
      & \citet{sriraman2026behavior}, Thm.~17
      & $\dfrac{H\,|\Pi|\log(|\Pi|/\delta)}{(1-\eta)^2\varepsilon^2}$
      & upper (prob.\ $1-\delta$) \\
      & \citet{sriraman2026behavior}, Prop.~21
      & $\dfrac{\eta H}{(1-\eta)^2\varepsilon^2}$
      & lower \\
      & \textbf{This work}
      & $\dfrac{1-\eta+\eta H/\varepsilon}{(1-\eta)^2}\cdot\dfrac{\log|\Pi|}{\varepsilon}$
      & upper and lower \\
    \midrule
    bounded $\kappa$
      & \citet{sriraman2026behavior}, Thm.~16
      & $\dfrac{(1+\eta\kappa)\,|\Pi|\log(|\Pi|/\delta)}{(1-\eta)^2\varepsilon}$
      & upper (prob.\ $1-\delta$) \\
      & \citet{sriraman2026behavior}, Prop.~22
      & $\dfrac{\eta\kappa}{(1-\eta)^2\varepsilon}$ \ for $\kappa<\dfrac1{16\varepsilon}$
      & lower \\
      & \textbf{This work}
      & $\dfrac{1-\eta+\eta\min(\kappa,H/\varepsilon)}{(1-\eta)^2}\cdot\dfrac{\log|\Pi|}{\varepsilon}$
      & upper and lower \\
    \bottomrule
  \end{tabular}
  \caption{Number of episodes for error $\varepsilon$ with a noisy expert, up to universal constants. The lower bounds of \citet{sriraman2026behavior} use two policies. Our bounds hold in expectation as stated, and they hold with probability $1-\delta$ after $\log(|\Pi|/\delta)$ replaces $\log|\Pi|$.}
  \label{tab:comparison}
\end{table}

\paragraph{Known noise in other problems.}
A learner that knows how labels are corrupted can undo part of the corruption.
With labels flipped at known rates, a corrected loss estimates the clean loss without bias \citep{natarajan2013learning}, and a known matrix of flip probabilities corrects the training of neural networks \citep{patrini2017making}.
Local differential privacy adds known noise on purpose, and its minimax rates measure what this noise costs \citep{duchi2018minimax}.
In online prediction through a known noisy channel, the number of mistakes grows with the logarithm of the class size and with the inverse of a Hellinger separation of the channel \citep{wu2026robust}.
In all these problems, each label concerns a single example.
In imitation learning, the policy of the learner decides where labels appear, and one episode has to inform about many candidates.

\paragraph{Shared episodes.}
To judge many candidates in the same episodes, the learner must judge each candidate on trajectories that another policy produced.
How well this works depends on what the expert shows at each step.
A deterministic expert shows its full choice in one action, and the number of episodes is then of order $\log|\Pi|/\varepsilon$ for every horizon \citep[Theorem~31]{li2025interactive}.
A stochastic expert that reveals its whole action distribution, as a language model can in on-policy distillation \citep{agarwal2024onpolicy}, allows a bound of the same form, also for classes that miss the expert \citep[Theorem~3.4]{liu2026reverse}.
With one sampled action per history, the online analysis of \citet{foster2024behavior} keeps a factor of $H$, which they call spurious for stationary policies.
A comparison of stochastic policies on each other's trajectories by \citet[Lemma~B.8]{liu2026reverse} bounds the error of one policy only together with the error of the other.
Tempered aggregation makes policies drawn from its weights agree with the expert on each other's trajectories without a factor of $H$ \citep[supplement, Theorem~C.1]{chen2022unified}.
In the decision-estimation framework of \citet{foster2021statistical}, which \citet[Definition~8 and Theorem~9]{chen2022unified} extend to general learning goals, the comparison inequality is what bounds the coefficient of imitation learning without a factor of $H$.
It remains to turn this agreement into a small error.

%% file: section/3_problem_and_algorithm.tex
\section{Problem and Algorithm}
\label{sec:problem}

The learner wants the trajectories of the expert policy, but it sees only noisy labels on its own trajectories.
These labels tell the learner something about the candidates, even when all candidates share the episodes.

\subsection{The Problem}
\label{sec:setup}

An episode has $H$ steps, and $H$ is the horizon.
Before the action $a_h$ at step $h$, the history $\xi_h$ contains the states and actions so far, and the next state follows a fixed law given $\xi_h$ and $a_h$.
A policy $\pi$ chooses $a_h$ from a distribution $\pi(\cdot\mid\xi_h)$ that may depend on the whole history.
The trajectory $\tau$ of an episode is its last history together with the last action, and $\mathbb P^\pi$ denotes its distribution when $\pi$ acts.
The sets of states and actions are countable.

The learner knows a finite policy class $\Pi$, whose elements we call candidates, and the expert policy $\pi^\star$ belongs to $\Pi$.
The noisy expert follows $\pi^\star$ with probability $1-\eta$ and a corruption distribution $\nu$ otherwise.
We call a label drawn from $\nu$ a mistake.
For every policy $\pi$, its noisy version is
\begin{equation}
  \label{eq:noisy}
  \pi_\eta(\cdot\mid\xi)=(1-\eta)\,\pi(\cdot\mid\xi)+\eta\,\nu(\cdot\mid\xi).
\end{equation}
The learner knows $\eta\in[0,1)$ and $\nu$, but not $\pi^\star$.
In each of $n$ rounds, the learner fixes a policy, rolls it out for one episode, and receives at every history $\xi_h$ of the episode a label $a'_h$ drawn from $\pi^\star_\eta(\cdot\mid\xi_h)$, independently of everything else.
The labels do not change the course of the episode.
After the last round, the learner outputs a policy $\hat\pi$.

For two distributions $p$ and $q$ on a countable set, $D_{\mathsf H}^2(p,q)=1-\sum_a\sqrt{p_a\,q_a}$ is the squared Hellinger distance, and we write $D(\pi,\pi')=D_{\mathsf H}^2(\mathbb P^\pi,\mathbb P^{\pi'})$.
The error of the learner is $D(\pi^\star,\hat\pi)\in[0,1]$.
It controls the expected reward for every reward whose total over an episode lies in $[0,1]$, because the two expected totals differ by at most $\sqrt{2D(\pi^\star,\hat\pi)}$.

\subsection{Evidence from One Episode}
\label{sec:evidence}

Labels on a trajectory tell the learner how far the noisy version of a candidate is from the noisy expert along that trajectory.
For policies $\pi''$, $\pi$, and $\pi'$, we measure this by
\begin{equation}
  \label{eq:g}
  g(\pi'',\pi;\pi')
  =1-\mathbb E_{\mathbb P^{\pi'}}\bigg[\prod_{h=1}^H\sum_{a}\sqrt{\pi''(a\mid\xi_h)\,\pi(a\mid\xi_h)}\,\bigg]\in[0,1].
\end{equation}
Given the histories of an episode of $\pi'$, the labels under $\pi''$ and under $\pi$ are independent across steps, and the product equals one minus the squared Hellinger distance between the two distributions of the labels.
So $g(\pi^\star_\eta,\pi_\eta;\pi')$ is the evidence against the candidate $\pi$ that an episode of $\pi'$ offers.
It depends on the noise and on the policy that the learner rolls out.

Without noise, a candidate that agrees with the expert on its own trajectories is close to the expert, since $D(\pi^\star,\pi)$ is at most a constant times $g(\pi^\star,\pi;\pi)$ \citep[Lemma~4]{sriraman2026behavior}.
A learner that rolls out every candidate in turn can use this bound, but it spends separate episodes on each candidate and pays a factor $|\Pi|$.
A learner that shares episodes must judge a candidate on the trajectories of another policy.
In an episode with two steps, let the first action lead to a left or a right state, and let three policies act as follows.
\begin{center}
  \begin{tabular}{@{}lccc@{}}
    \toprule
    & first step & left state & right state \\
    \midrule
    expert $\pi^\star$ & left & $a$ & $a$ \\
    candidate $\pi$ & left & $b$ & $a$ \\
    candidate $\pi'$ & right & $a$ & $a$ \\
    \bottomrule
  \end{tabular}
\end{center}
The candidate $\pi'$ never visits the left state, so its episodes give no evidence against $\pi$, and $g(\pi^\star,\pi;\pi')=0$ although $D(\pi^\star,\pi)=1$.
The episodes of $\pi$ show at once that $\pi'$ goes the wrong way, and $g(\pi^\star,\pi';\pi)=1$.
Thus the evidence against $\pi$ from the episodes of $\pi'$ can vanish, while the evidence against $\pi'$ from the episodes of $\pi$ exposes the pair.

\subsection{The Algorithm}
\label{sec:algorithm}

Algorithm~\ref{alg:main} keeps weights on the class and uses the weights for two purposes.
The learner draws the policy that it rolls out from the weights, and the update multiplies the weight of every candidate by the square root of the probability that the noisy version of the candidate gives to the labels.
This update is the exponentially weighted average forecaster \citep[Section~2.1]{cesabianchi2006prediction} for the logarithmic loss of the labels with learning rate $1/2$.
\begin{algorithm}[t]
\caption{Exponential weights with one policy per episode}
\label{alg:main}
\begin{algorithmic}[1]
  \Require policy class $\Pi$, noise level $\eta$, corruption distribution $\nu$, number of episodes $n$
  \State Set $w_1(\pi)=1/|\Pi|$ for every $\pi\in\Pi$
  \For{$t=1,\dots,n$}
    \State Draw $\pi_t\sim w_t$ and roll out $\pi_t$ for the whole episode
    \State Receive the labels $a'_1,\dots,a'_H$ at the histories $\xi_1,\dots,\xi_H$ of this episode
    \State Set $w_{t+1}(\pi)\propto w_t(\pi)\prod_{h=1}^H\sqrt{\pi_\eta(a'_h\mid\xi_h)}$ for every $\pi\in\Pi$
  \EndFor
  \State \Return the policy $\hat\pi$ that draws $T$ uniformly from $\{1,\dots,n\}$ and $\pi\sim w_T$ at the start of every episode and rolls out $\pi$ for the whole episode
\end{algorithmic}
\end{algorithm}
These weights are the tempered aggregation of \citet{chen2022unified} with exponent $1/2$.
For independent samples, the corresponding bound goes back to \citet[Corollary~3.1]{zhang2006epsilon}.
The output $\hat\pi$ is a single policy in the sense of Section~\ref{sec:setup}.
Given the earlier actions of an episode, the draw of $T$ and $\pi$ has a conditional distribution, and the next action of $\hat\pi$ follows the mixture of the candidates under it.

Each round updates every weight once per step, so the running time grows with $|\Pi|$.
For classes that choose their behavior separately in different parts of the history space, the weights factor over these parts, and the time grows only with the sizes of the parts (Proposition~\ref{prop:cells} in Appendix~\ref{app:weights}).

Since the rolled-out policy is itself a draw from the weights, the average of $g(\pi^\star_\eta,\pi_\eta;\pi')$ over two independent draws measures the evidence of round $t$.
Its total over all rounds is at most $\log|\Pi|$, so in most rounds two draws agree with the noisy expert on each other's trajectories.

\begin{lemma}[\citealp{chen2022unified}]
\label{lem:potential}
Let $\Phi_t$ be the average of $g(\pi^\star_\eta,\pi_\eta;\pi')$ over independent draws $\pi$ and $\pi'$ from the weights $w_t$ of Algorithm~\ref{alg:main}.
\begin{enumerate}
  \item[(a)] The expected sum satisfies $\sum_{t=1}^n\mathbb E\,\Phi_t\le\log|\Pi|$.
  \item[(b)] For every $\delta\in(0,1]$, we have $\sum_{t=1}^n\Phi_t\le\log(|\Pi|/\delta)$ with probability at least $1-\delta$.
\end{enumerate}
\end{lemma}

Appendix~\ref{app:proofs} contains all proofs that the main text omits.
The error $D(\pi^\star,\pi)$ concerns the clean policies on their own trajectories, whereas the lemma controls the noisy policies on the trajectories of a second draw.
Two steps separate them,
\[
  g(\pi^\star_\eta,\pi_\eta;\pi')
  \;\xrightarrow{\ \text{noise}\ }\;
  g(\pi^\star,\pi;\pi')
  \;\xrightarrow{\ \text{other trajectories}\ }\;
  D(\pi^\star,\pi) .
\]
The second step involves no noise, and we take it first.

%% file: section/4_comparison.tex
\section{A Comparison Inequality}
\label{sec:comparison}

The evidence judges a candidate on the trajectories of another policy, whereas the error judges the candidate on its own trajectories.
For deterministic policies, the first deviation from the expert connects the evidence with the error.
Let $\pi^\star$, $\pi$, and $\pi'$ be deterministic.
Let $\mathcal E$ be the set of trajectories that reach a history at which $\pi$ acts differently from $\pi^\star$ and $\pi'$ has not acted differently before, and let $\mathcal E'$ be the set of trajectories that reach a history at which $\pi'$ acts differently from $\pi^\star$ and $\pi$ has not acted differently up to and including this history.
The three policies coincide before such a history, so $\mathbb P^{\pi'}(\mathcal E)=\mathbb P^{\pi^\star}(\mathcal E)$ and $\mathbb P^{\pi}(\mathcal E')=\mathbb P^{\pi^\star}(\mathcal E')$.
On $\mathcal E$, the episode of $\pi'$ shows that $\pi$ disagrees with the expert, and on $\mathcal E'$, the episode of $\pi$ shows that $\pi'$ disagrees with the expert.
This gives
\begin{align*}
  D(\pi^\star,\pi)
  &=\mathbb P^{\pi^\star}(\pi\text{ deviates from }\pi^\star) \\
  &\le\mathbb P^{\pi^\star}(\mathcal E)+\mathbb P^{\pi^\star}(\mathcal E') \\
  &=\mathbb P^{\pi'}(\mathcal E)+\mathbb P^{\pi}(\mathcal E') \\
  &\le g(\pi^\star,\pi;\pi')+g(\pi^\star,\pi';\pi).
\end{align*}
For deterministic Markov policies, \citet[Lemma~36]{li2025interactive} prove a symmetric form of this bound.
A stochastic policy has no first deviation, and it may differ a little from the expert at every history.
For a history $\xi$, let
\[
  d(\xi)=D_{\mathsf H}^2\big(\pi^\star(\cdot\mid\xi),\pi(\cdot\mid\xi)\big)
  \qquad\text{and}\qquad
  d'(\xi)=D_{\mathsf H}^2\big(\pi^\star(\cdot\mid\xi),\pi'(\cdot\mid\xi)\big).
\]
With $\sum_a\sqrt{p_a\,q_a}=1-D_{\mathsf H}^2(p,q)$, the evidence becomes
\begin{equation}
  \label{eq:g-product}
  g(\pi^\star,\pi;\pi')=1-\mathbb E_{\mathbb P^{\pi'}}\bigg[\prod_{h=1}^H\big(1-d(\xi_h)\big)\bigg].
\end{equation}
Small differences at many histories add up in this product, and the deterministic bound still holds up to a constant.

\begin{theorem}[Comparison inequality]
\label{thm:comparison}
All policies $\pi^\star$, $\pi$, and $\pi'$ satisfy
\[
  D(\pi^\star,\pi)\le120\,\big[g(\pi^\star,\pi;\pi')+g(\pi^\star,\pi';\pi)\big].
\]
\end{theorem}
The inequality concerns arbitrary policies and contains no noise and no algorithm, and its constant does not depend on the horizon.

\subsection{Imitating a Noiseless Expert}
\label{sec:noiseless}

In Algorithm~\ref{alg:main}, the policy that the learner rolls out and the candidates that it judges come from the same weights.
For independent draws $\pi$ and $\pi'$ from $w_t$, the two terms of Theorem~\ref{thm:comparison} therefore have the same average, and
\begin{equation}
  \label{eq:round}
  \sum_{\pi\in\Pi}w_t(\pi)\,D(\pi^\star,\pi)\le240\,\mathbb E_{\pi,\pi'\sim w_t}\,g(\pi^\star,\pi;\pi').
\end{equation}
The output $\hat\pi$ rolls out a candidate drawn from the weights of a uniform round, so $\mathbb P^{\hat\pi}$ is an average of the distributions $\mathbb P^\pi$, and the convexity of the squared Hellinger distance gives
\begin{equation}
  \label{eq:output}
  D(\pi^\star,\hat\pi)\le\frac1n\sum_{t=1}^n\sum_{\pi\in\Pi}w_t(\pi)\,D(\pi^\star,\pi).
\end{equation}
If the expert makes no mistakes, the right side of~\eqref{eq:round} is the evidence of Lemma~\ref{lem:potential}.

\begin{theorem}[Noiseless stochastic expert]
\label{thm:noiseless}
If $\eta=0$, then the output of Algorithm~\ref{alg:main} satisfies
\[
  \mathbb E\,D(\pi^\star,\hat\pi)\le240\,\frac{\log|\Pi|}{n}.
\]
Conversely, let $M\ge2$, $H\ge1$, and $\varepsilon\in(0,1/64]$.
There are a Markov decision process with horizon $H$ and a policy class $\Pi$ with $|\Pi|=M$ such that every learner with at most $\frac1{120}\cdot\frac{\log M}{\varepsilon}$ rounds satisfies $\mathbb E\,D(\pi^\star,\hat\pi)>\varepsilon$ for some $\pi^\star\in\Pi$, even if it knows the Markov decision process.
\end{theorem}

\begin{proof}[Proof of the upper bound in Theorem~\ref{thm:noiseless}]
By~\eqref{eq:output}, \eqref{eq:round}, and Lemma~\ref{lem:potential},
\[
  \mathbb E\,D(\pi^\star,\hat\pi)\le\frac{240}{n}\sum_{t=1}^n\mathbb E\,\Phi_t\le\frac{240\,\log|\Pi|}{n}.
\]
\end{proof}

An expert that shows a single sampled action per history thus needs a number of episodes that does not depend on the horizon, even when the learner fixes its policy before the episode.
This number is the first factor in Theorem~\ref{thm:informal}.
With noise, the lemma controls the evidence about the noisy policies instead, and the step to the clean evidence determines the price.

\subsection{Proof of the Comparison Inequality}
\label{sec:comparison-proof}

\begin{figure}[htbp]
  \centering
  \includegraphics{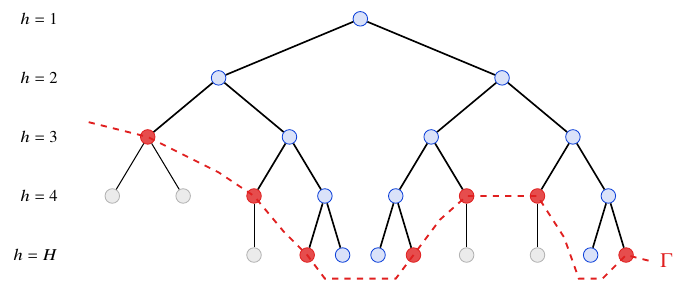}
  \caption{Stopping in the proof of Proposition~\ref{prop:candidates}. Each node is a history, which $\pi$ and $\pi'$ reach with the probabilities $x(\xi)$ and $y(\xi)$. The red histories form $\Gamma$. Each is the first history on its path at which $\sum_{j\le h}d(\xi_j)$ or $\sum_{j\le h}d'(\xi_j)$ reaches the threshold $\vartheta$, and paths on which neither sum reaches $\vartheta$ contain no history of $\Gamma$. The proof bounds the loss of overlap $\ell(\xi)$ at a history $\xi$ before $\Gamma$ (blue) by $4\,[y(\xi)\,d(\xi)+x(\xi)\,d'(\xi)]$ and the total loss at a history $\xi$ in $\Gamma$ and at all its extensions by $2\min\big(x(\xi),y(\xi)\big)$, so the gray histories after $\Gamma$ add nothing further.}
  \label{fig:stopping}
\end{figure}

The main step compares the two candidates directly.
Its proof follows the overlap of their trajectories, stops counting on a trajectory once the sum of $d$ or the sum of $d'$ along it reaches a threshold, assigns the loss of overlap before the stop to the expert with crossed weights, and averages over the stopping threshold (Figure~\ref{fig:stopping}).

\begin{proposition}
\label{prop:candidates}
All policies $\pi^\star$, $\pi$, and $\pi'$ satisfy
\[
  D(\pi,\pi')\le6\,\big[g(\pi^\star,\pi;\pi')+g(\pi^\star,\pi';\pi)\big].
\]
\end{proposition}

\begin{proof}
Let $x(\xi)$ and $y(\xi)$ be the probabilities that $\pi$ and $\pi'$ reach the history $\xi$, and let $m(x,y)=2xy/(x+y)$ be the harmonic mean with $m(0,0)=0$.
It satisfies $m(x,y)\le\sqrt{xy}$ and $m(x,y)\le2\min(x,y)$.

\emph{Step 1. Loss of overlap.}
We measure the overlap of the two policies at step $h\le H$ by $O_h=\sum_{\xi_h}m(x(\xi_h),y(\xi_h))$ and their final overlap by $O_{H+1}=\sum_\tau m(\mathbb P^{\pi}(\tau),\mathbb P^{\pi'}(\tau))$.
The choice of an action at $\xi$ reduces the overlap by
\[
  \ell(\xi)=m\big(x(\xi),y(\xi)\big)-\sum_a m\big(x(\xi)\,\pi(a\mid\xi),\,y(\xi)\,\pi'(a\mid\xi)\big)\ge0 ,
\]
because $m$ is concave and homogeneous.
A state transition multiplies both arguments of $m$ by the same probability and does not change the overlap.
Since $O_1=1$, we obtain
\begin{align*}
  D(\pi,\pi')
  &=1-\sum_\tau\sqrt{\mathbb P^{\pi}(\tau)\,\mathbb P^{\pi'}(\tau)} \\
  &\le O_1-O_{H+1} \\
  &=\sum_{h=1}^H(O_h-O_{h+1}) \\
  &=\sum_\xi\ell(\xi),
\end{align*}
where the last sum runs over the histories of all steps.

\emph{Step 2. Stopping.}
Let $\Gamma$ be a set of histories such that no element of $\Gamma$ extends another.
The total loss at a history $\xi\in\Gamma$ and at all its extensions is at most the overlap $m(x(\xi),y(\xi))$.
Therefore
\begin{equation}
  \label{eq:stopping}
  D(\pi,\pi')\le\sum_{\xi\text{ before }\Gamma}\ell(\xi)+2\sum_{\xi\in\Gamma}\min\big(x(\xi),y(\xi)\big),
\end{equation}
where $\xi$ is before $\Gamma$ if it neither belongs to $\Gamma$ nor extends an element of $\Gamma$.
\citet[Theorem~3.1]{dzhaparidze1990hellinger} prove a similar bound with the average of $x$ and $y$ in place of the minimum.
Step~4 needs the minimum, because it bounds this term by $x$ at some histories and by $y$ at others.

The stopping keeps the horizon out of the bound. Without it, Step~4 would face the whole sum $\sum_hd(\xi_h)$ along a trajectory, which can be of order $H$ times larger than $g(\pi^\star,\pi;\pi')$, for example $H/2$ against at most $1$ if $d=\frac12$ at every history.

\emph{Step 3. Crossed weights.}
We claim that
\begin{equation}
  \label{eq:crossed}
  \ell(\xi)\le4\,\big[\,y(\xi)\,d(\xi)+x(\xi)\,d'(\xi)\,\big].
\end{equation}
The difference between $\pi$ and the expert carries the probability that $\pi'$ reaches $\xi$, and vice versa.
This replaces the observation that each candidate reveals the first deviation of the other.
The harmonic mean is essential here.
The geometric mean would give the difference $d(\xi)$ the weight $\sqrt{xy}$, which can be far larger than $y$ if $\pi'$ rarely reaches $\xi$.

To prove the claim, we fix $\xi$ and omit it from the notation.
If $x=0$ or $y=0$, then $\ell=0$.
Otherwise let $p=\pi(\cdot\mid\xi)$, $q=\pi'(\cdot\mid\xi)$, $\lambda=x/(x+y)$, and $\bar\lambda=1-\lambda$.
With sums over the actions for which $p_a+q_a>0$, we have
\begin{align*}
  \ell
  &=m(x,y)\bigg[1-\sum_a\frac{p_aq_a}{\lambda p_a+\bar\lambda q_a}\bigg] \\
  &=m(x,y)\sum_a\frac{\lambda\bar\lambda\,(p_a-q_a)^2}{\lambda p_a+\bar\lambda q_a} \\
  &\le m(x,y)\sum_a\big(\sqrt{p_a}-\sqrt{q_a}\big)^2 \\
  &=2\,m(x,y)\,D_{\mathsf H}^2(p,q) \\
  &\le\frac{4xy}{x+y}\Big[\frac{x+y}{x}\,d+\frac{x+y}{y}\,d'\Big] \\
  &=4\,(y\,d+x\,d').
\end{align*}
By the Cauchy--Schwarz inequality, $\lambda\bar\lambda\,(\sqrt{p_a}+\sqrt{q_a})^2\le\lambda p_a+\bar\lambda q_a$, which gives the first inequality.
The first four lines do not involve the expert, and their sum over all histories is a bound of \citet[Remark~3.2]{dzhaparidze1990hellinger}.
The second inequality introduces the expert and crosses the weights.
It is the triangle inequality for the Hellinger distance in the form $(\alpha+\beta)^2\le(1+\frac yx)\,\alpha^2+(1+\frac xy)\,\beta^2$.

\emph{Step 4. Random threshold.}
Along a trajectory, let
\[
  U_h=\sum_{j\le h}d(\xi_j)
  \qquad\text{and}\qquad
  W_h=\sum_{j\le h}d'(\xi_j).
\]
For a threshold $\vartheta>0$, let $\Gamma$ contain the first history of each trajectory with $U_h\ge\vartheta$ or $W_h\ge\vartheta$.
Both sums stay below $\vartheta$ before $\Gamma$.
At a history in $\Gamma$, we bound the minimum of $x$ and $y$ by $y$ if $U_h\ge\vartheta$ and by $x$ otherwise.
With~\eqref{eq:crossed}, the bound~\eqref{eq:stopping} becomes
\begin{align*}
  D(\pi,\pi')
  &\le4\,\mathbb E_{\mathbb P^{\pi'}}\bigg[\sum_{h=1}^Hd(\xi_h)\,\mathbf 1\{U_h<\vartheta\}\bigg]+2\,\mathbb P^{\pi'}(U_H\ge\vartheta) \\
  &\quad+4\,\mathbb E_{\mathbb P^{\pi}}\bigg[\sum_{h=1}^Hd'(\xi_h)\,\mathbf 1\{W_h<\vartheta\}\bigg]+2\,\mathbb P^{\pi}(W_H\ge\vartheta).
\end{align*}
This bound holds for every $\vartheta$, so it also holds on average over an exponential random variable $\vartheta$ with mean one.
For a fixed trajectory, the average over $\vartheta$ satisfies
\begin{align*}
  \mathbb E_\vartheta\bigg[\sum_{h=1}^Hd(\xi_h)\,\mathbf 1\{U_h<\vartheta\}\bigg]
  &=\sum_{h=1}^H(U_h-U_{h-1})\,e^{-U_h} \\
  &\le\int_0^{U_H}e^{-t}\,dt \\
  &=1-e^{-U_H}, \\
  \mathbb E_\vartheta\big[\mathbf 1\{U_H\ge\vartheta\}\big]
  &=1-e^{-U_H},
\end{align*}
and the same holds for $W_h$.
Since $\prod_h(1-d(\xi_h))\le e^{-U_H}$, equation~\eqref{eq:g-product} yields
\begin{align*}
  D(\pi,\pi')
  &\le6\,\mathbb E_{\mathbb P^{\pi'}}\big[1-e^{-U_H}\big]+6\,\mathbb E_{\mathbb P^{\pi}}\big[1-e^{-W_H}\big] \\
  &\le6\,g(\pi^\star,\pi;\pi')+6\,g(\pi^\star,\pi';\pi).
\end{align*}
A fixed threshold $\vartheta=1$ in place of the random one yields the constant $6/(1-1/e)\approx9.5$, so the random threshold only improves the constant.
\end{proof}

For the error of $\pi$ on its own trajectories, Proposition~\ref{prop:candidates} with $\pi$ as the expert and $\pi^\star$ and $\pi$ as the candidates gives $D(\pi^\star,\pi)\le6\,[g(\pi,\pi^\star;\pi)+g(\pi,\pi;\pi^\star)]$.
Here $g(\pi,\pi;\pi^\star)=0$, and $g$ is symmetric in its first two arguments, so
\begin{equation}
  \label{eq:own}
  D(\pi^\star,\pi)\le6\,g(\pi^\star,\pi;\pi).
\end{equation}

\begin{proof}[Proof of Theorem~\ref{thm:comparison}]
Let $G=g(\pi^\star,\pi;\pi')+g(\pi^\star,\pi';\pi)$, and let $f(\tau)=1-\prod_h(1-d(\xi_h))\in[0,1]$ for a trajectory $\tau$.
Equation~\eqref{eq:g-product} shows that $f$ has the expectation $g(\pi^\star,\pi;\pi)$ under $\mathbb P^{\pi}$ and the expectation $g(\pi^\star,\pi;\pi')$ under $\mathbb P^{\pi'}$.
The triangle inequality in $\ell_2$ and Proposition~\ref{prop:candidates} give
\begin{align*}
  \sqrt{g(\pi^\star,\pi;\pi)}
  &\le\sqrt{g(\pi^\star,\pi;\pi')}+\bigg(\sum_\tau f(\tau)\Big(\sqrt{\mathbb P^{\pi}(\tau)}-\sqrt{\mathbb P^{\pi'}(\tau)}\Big)^2\bigg)^{1/2} \\
  &\le\sqrt G+\sqrt{2D(\pi,\pi')} \\
  &\le(1+\sqrt{12})\,\sqrt G .
\end{align*}
With~\eqref{eq:own}, we conclude that $D(\pi^\star,\pi)\le6\,(1+\sqrt{12})^2\,G\le120\,G$.
\end{proof}

%% file: section/5_optimal_rates.tex
\section{The Price of Noise}
\label{sec:rates}

Lemma~\ref{lem:potential} controls the evidence about the noisy versions $\pi^\star_\eta$ and $\pi_\eta$, while~\eqref{eq:round} uses the evidence about $\pi^\star$ and $\pi$.
The price of noise is what the learner pays to pass from the one to the other.

\subsection{What Noise Hides}
\label{sec:hiding}

A history with three actions $(a_1,a_2,a_3)$ shows how noise weakens the evidence \citep[Proposition~22]{sriraman2026behavior}.
For $\kappa\ge1$ and $0<u\le1/(2\kappa)$, let the expert, a candidate $\pi$, and the noise play
\[
  \pi^\star=(u,\,1-u,\,0),\qquad
  \pi=(0,\,1-u,\,u),\qquad
  \nu=(\kappa u,\,1-2\kappa u,\,\kappa u).
\]
The squared Hellinger distance between $\pi^\star$ and $\pi$ equals $u$, and for their noisy versions
\begin{equation}
  \label{eq:masking}
  D_{\mathsf H}^2(\pi^\star_\eta,\pi_\eta)
  =\frac{(1-\eta)^2\,u}{\big(\sqrt{1-\eta+\eta\kappa}+\sqrt{\eta\kappa}\big)^2}
  \le\frac{(1-\eta)^2}{4\eta\kappa}\,u .
\end{equation}
The expert and the candidate disagree only about $a_1$ and $a_3$, which each of them plays with probability $u$.
The noise plays these actions with probability $\eta\kappa u$, so when $\eta\kappa$ is large, a label $a_1$ is most likely a mistake and carries little information about $\pi^\star$.
Noise therefore hides a difference that lies in actions which the noise plays much more often than the candidates, and the following condition, which extends Definition~4 of \citet{sriraman2026behavior} to policies that depend on the history, limits this ratio.

\begin{definition}[$\kappa$-domination]
\label{def:domination}
Let $\kappa\in[0,\infty]$.
The noise $\nu$ is \emph{$\kappa$-dominated} by two policies $\pi$ and $\pi'$ if
\[
  \nu(a\mid\xi)\le\kappa\,\big(\pi(a\mid\xi)+\pi'(a\mid\xi)\big)
\]
for every history $\xi$ and every action $a$ with $\pi(a\mid\xi)+\pi'(a\mid\xi)>0$.
It is $\kappa$-dominated by the policy class $\Pi$ if it is $\kappa$-dominated by $\pi^\star$ and $\pi$ for every $\pi\in\Pi$.
For $\kappa=\infty$, the definition imposes no condition on $\nu$.
For $\kappa=0$, the noise never plays an action that a candidate might play.
\end{definition}

\begin{lemma}[Noise at one history]
\label{lem:one-history}
For the action distributions $p$ and $q$ of two policies at one history, let $p_\eta=(1-\eta)p+\eta\nu$, $q_\eta=(1-\eta)q+\eta\nu$, $d=D_{\mathsf H}^2(p,q)$, and $d_\eta=D_{\mathsf H}^2(p_\eta,q_\eta)$.
\begin{enumerate}
  \item[(a)] If $\nu_a\le\kappa(p_a+q_a)$ for every action $a$ with $p_a+q_a>0$, then $d\le L\,d_\eta$ with
  \[
    L=\frac{2(1-\eta+2\eta\kappa)}{(1-\eta)^2}.
  \]
  \item[(b)] For every $\nu$, we have $(1-\eta)\,d\le2d_\eta+\sqrt{2\eta d_\eta}$.
\end{enumerate}
\end{lemma}

With $\kappa$-domination, the noise shrinks the distance at a history by at most a factor that is linear in $\kappa$.
Without it, a small noisy distance $d_\eta$ allows a clean distance of order $\sqrt{d_\eta}$.
Along a trajectory, the evidence collects the distances at all histories.

\begin{lemma}[Noise along a trajectory]
\label{lem:trajectory}
Let $c_0=1-1/e$, and let $\pi^\star$, $\pi$, and $\pi'$ be arbitrary policies.
\begin{enumerate}
  \item[(a)] If $\nu$ is $\kappa$-dominated by $\pi^\star$ and $\pi$, then $g(\pi^\star,\pi;\pi')\le L\,g(\pi^\star_\eta,\pi_\eta;\pi')$.
  \item[(b)] For every $\nu$, we have
  \[
    g(\pi^\star,\pi;\pi')\le\alpha\,g(\pi^\star_\eta,\pi_\eta;\pi')+\beta\sqrt{g(\pi^\star_\eta,\pi_\eta;\pi')}
  \]
  with $\alpha=\dfrac{2}{(1-\eta)c_0}$ and $\beta=\dfrac{\sqrt{2\eta H}}{(1-\eta)\sqrt{c_0}}$.
\end{enumerate}
\end{lemma}

Part~(a) of Lemma~\ref{lem:one-history} is Lemma~2 of \citet{sriraman2026behavior}, part~(b) takes the place of their Lemma~3 for arbitrary noise, and Lemma~\ref{lem:trajectory} extends their Propositions~18 and~19 from the trajectories of one of the two compared policies to the trajectories of any third policy.
In part~(a) of Lemma~\ref{lem:trajectory}, the factor $L$ is the same as at a single history and does not depend on $H$.
In part~(b), the square roots of the distances at $H$ histories add up to at most $\sqrt H$ times the square root of their sum, and this is the only point where the horizon enters the price.

\subsection{Upper Bound}
\label{sec:upper}

Lemma~\ref{lem:trajectory} holds for every pair of policies, so it applies to the draws of Algorithm~\ref{alg:main}.
With~\eqref{eq:round}, \eqref{eq:output}, and Lemma~\ref{lem:potential}, each of its parts gives a number of episodes, and the algorithm reaches the smaller number without knowing $\kappa$.
Up to constants, this number is $\log|\Pi|/\varepsilon$ times the price of noise
\begin{equation}
  \label{eq:price}
  \mathcal P_\varepsilon=\frac{1-\eta+\eta\min(\kappa,H/\varepsilon)}{(1-\eta)^2} ,
\end{equation}
in which $\kappa$ comes from the factor $L$ and $H/\varepsilon$ from the square root.

\begin{figure}[tb]
  \centering
  \includegraphics{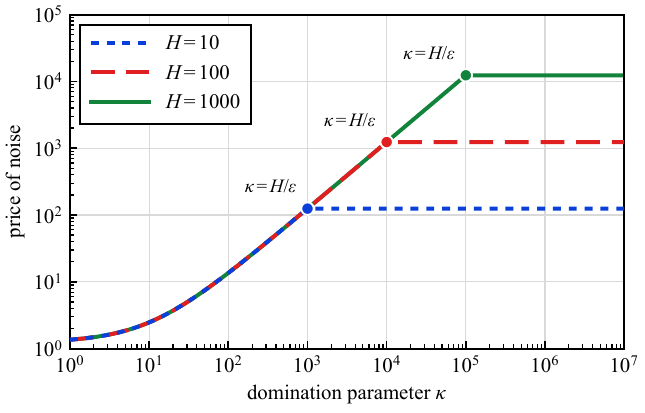}
  \caption{The price of noise $\mathcal P_\varepsilon$ for $\eta=0.1$, $\varepsilon=0.01$, and three horizons, without universal constants. The price grows with $\kappa$ up to $\kappa=H/\varepsilon$ and stays constant beyond.}
  \label{fig:price}
\end{figure}

\begin{theorem}[Upper bound]
\label{thm:upper}
Let $\varepsilon\in(0,1]$, $\kappa\in[0,\infty]$, and $|\Pi|\ge2$, and let $\nu$ be $\kappa$-dominated by $\Pi$.
There is a universal constant $K\le7.3\cdot10^5$ such that Algorithm~\ref{alg:main} satisfies $\mathbb E\,D(\pi^\star,\hat\pi)\le\varepsilon$ whenever
\[
  n\ge K\,\mathcal P_\varepsilon\,\frac{\log|\Pi|}{\varepsilon}.
\]
\end{theorem}

As Figure~\ref{fig:price} shows, the price grows linearly in $\kappa$ up to $\kappa=H/\varepsilon$, where small differences can be hidden at every step, and does not grow beyond.

\subsection{Lower Bound and Optimal Rate}
\label{sec:lower}

The lower bounds rest on two families of hard instances.
When $\eta\kappa$ is large, an episode contains the three-action example at about $\varepsilon\kappa$ steps.
These steps fit into an episode only if $\varepsilon\kappa$ is at most of order $H$, which is where the minimum in the price comes from.
When $\eta\kappa$ is small, two candidates without rare actions are harder to tell apart.
In both families, the first state of an episode is drawn uniformly from $\lfloor\log_2|\Pi|\rfloor$ copies of the construction, in which the candidates differ independently, and this gives the factor $\log|\Pi|$.
The instances extend the lower bounds of \citet[Propositions~21 and~22]{sriraman2026behavior}, which use two policies, to all values of $\kappa$ and all sizes of the class.

An instance consists of a Markov decision process with horizon $H$, a corruption distribution $\nu$, a policy class $\Pi$, and an expert $\pi^\star\in\Pi$ such that $\nu$ is $\kappa$-dominated by $\Pi$, and $\mathcal I(M,H,\eta,\kappa)$ denotes the set of instances with $|\Pi|=M$.

\begin{definition}[Optimal number of episodes]
\label{def:nstar}
For $\varepsilon\in(0,1)$, let $n^\star(\varepsilon;M,H,\eta,\kappa)$ be the smallest $n$ for which some learner, given $\Pi$, $\nu$, $\eta$, $\kappa$, $H$, $\varepsilon$, and $n$, satisfies $\mathbb E\,D(\pi^\star,\hat\pi)\le\varepsilon$ after $n$ rounds on every instance in $\mathcal I(M,H,\eta,\kappa)$.
\end{definition}

The number $n^\star_{\mathrm{hp}}(\varepsilon,\delta;M,H,\eta,\kappa)$ is defined in the same way for a learner that also knows $\delta$ and must reach $D(\pi^\star,\hat\pi)\le\varepsilon$ with probability at least $1-\delta$.

\begin{theorem}[Optimal rate]
\label{thm:characterization}
\label{thm:characterization-hp}
Let $M\ge2$, $H\ge1$, $\eta\in[0,1)$, and $\kappa\in[0,\infty]$, and let $K$ be the constant of Theorem~\ref{thm:upper}.
\begin{enumerate}
  \item[(a)] For $\varepsilon\in(0,1/64]$,
  \[
    \frac{1}{3000}\,\mathcal P_\varepsilon\,\frac{\log M}{\varepsilon}
    <n^\star(\varepsilon;M,H,\eta,\kappa)
    \le\bigg\lceil K\,\mathcal P_\varepsilon\,\frac{\log M}{\varepsilon}\bigg\rceil .
  \]
  \item[(b)] For $\varepsilon\in(0,1/256]$ and $\delta\in(0,1/16]$,
  \[
    \frac{1}{400000}\,\mathcal P_\varepsilon\,\frac{\log(M/\delta)}{\varepsilon}
    \le n^\star_{\mathrm{hp}}(\varepsilon,\delta;M,H,\eta,\kappa)
    \le\bigg\lceil K\,\mathcal P_\varepsilon\,\frac{\log(M/\delta)}{\varepsilon}\bigg\rceil .
  \]
\end{enumerate}
Algorithm~\ref{alg:main} attains both upper bounds.
Both lower bounds also hold for learners that know the Markov decision process and see each label before they act.
\end{theorem}

High confidence replaces $\log M$ by $\log(M/\delta)$ and leaves the price unchanged.
We did not optimize the constants.

A large $\kappa$ is possible only if the candidates play some actions with small probabilities.
Consider policies on $S$ states and $A$ actions that take the action distribution in every state from a finite menu.
If the menu contains only deterministic choices, every noise is $1$-dominated, and if all positive probabilities in the menu are at least $p_{\min}$, every noise is $(1/p_{\min})$-dominated.
Table~\ref{tab:classes} lists the numbers of episodes for these classes, and Proposition~\ref{prop:cells} lets Algorithm~\ref{alg:main} compute its weights efficiently for them.

\begin{table}[htbp]
  \centering
  \small
  \renewcommand{\arraystretch}{1.9}
  \setlength{\tabcolsep}{5pt}
  \begin{tabular}{@{}lll@{}}
    \toprule
    Menu for every state & $\kappa$ & Episodes \\
    \midrule
    $A$ deterministic choices & $\le1$ & $\dfrac{S\log A}{(1-\eta)^2\varepsilon}$ \\
    $N$ distributions, positive values $\ge p_{\min}$ & $\le\dfrac1{p_{\min}}$ & $\dfrac{S\log N}{(1-\eta)^2\varepsilon}\Big(1-\eta+\eta\min\Big(\dfrac1{p_{\min}},\dfrac H\varepsilon\Big)\Big)$ \\
    $N$ arbitrary distributions & can be $\infty$ & $\dfrac{S\log N}{(1-\eta)^2\varepsilon}\Big(1-\eta+\dfrac{\eta H}{\varepsilon}\Big)$ \\
    \bottomrule
  \end{tabular}
  \caption{Sufficient number of episodes for error $\varepsilon$ if a candidate chooses one entry of the menu for every state, up to universal constants. A separate choice for every step multiplies all entries of the last column by $H$.}
  \label{tab:classes}
\end{table}

\subsection{The Price in Reward}
\label{sec:reward}

For every reward whose total over an episode lies in $[0,1]$, the expected totals under two policies $\pi$ and $\pi'$ differ by at most the total variation distance $\mathrm{TV}(\pi,\pi')$ between $\mathbb P^\pi$ and $\mathbb P^{\pi'}$.
The largest loss in expected reward, over rewards that may be chosen after the output $\hat\pi$, equals $\mathrm{TV}(\pi^\star,\hat\pi)$, and a learner that may lose at most $\Delta$ in this sense needs $\mathrm{TV}(\pi^\star,\hat\pi)\le\Delta$.
Since $\mathrm{TV}\le\sqrt{2D}$, the error $\varepsilon=\Delta^2/2$ is enough, but the price of this error contains $\min(\kappa,H/\Delta^2)$, whereas the price in reward contains $\min(\kappa,H)$.

\begin{theorem}[Optimal rate in reward]
\label{thm:reward}
Let $\kappa\in[0,\infty]$, and let $\mathcal P_1$ be the price~\eqref{eq:price} for $\varepsilon=1$, which contains $\min(\kappa,H)$.
\begin{enumerate}
  \item[(a)] Let $\Delta\in(0,1]$ and $|\Pi|\ge2$, and let $\nu$ be $\kappa$-dominated by $\Pi$.
  Algorithm~\ref{alg:main} satisfies $\mathbb E\,\mathrm{TV}(\pi^\star,\hat\pi)\le\Delta$ whenever
  \begin{equation}
    \label{eq:reward-upper}
    n\ge6\cdot10^6\,\mathcal P_1\,\frac{\log|\Pi|}{\Delta^2} .
  \end{equation}
  \item[(b)] Let $M\ge2$, $H\ge1$, $\eta\in[0,1)$, and $\Delta\in(0,1/16]$.
  If a learner satisfies $\mathbb E\,\mathrm{TV}(\pi^\star,\hat\pi)\le\Delta$ on every instance in $\mathcal I(M,H,\eta,\kappa)$, then
  \[
    n\ge\frac1{1500}\,\mathcal P_1\,\frac{\log M}{\Delta^2} .
  \]
\end{enumerate}
\end{theorem}

Part~(b) extends the lower bound of \citet[Proposition~21]{sriraman2026behavior}, by which the factor $H$ is already necessary for two policies.
For $\kappa>H$, the proof of part~(a) compares each candidate with an intermediate policy that copies the expert at the actions whose labels come mostly from the noise.
With $\log(|\Pi|/\delta)$ in place of $\log|\Pi|$ in~\eqref{eq:reward-upper}, the learner reaches $\mathrm{TV}(\pi^\star,\hat\pi)\le\Delta$ with probability at least $1-\delta$.

\subsection{Approximate Knowledge of the Model}
\label{sec:weaker}

The learner has so far known the noise level, the corruption distribution, and a policy class that contains the expert.
If it knows them only approximately, it can run Algorithm~\ref{alg:main} on a finite set $\bar\Pi$ with a believed noise level $\hat\eta\in[0,1)$ and a believed corruption distribution $\hat\nu$.
The error of these beliefs is
\[
  \omega=\mathrm{kl}(\eta\,\|\,\hat\eta)+\eta\,\sup_\xi\mathrm{KL}\big(\nu(\cdot\mid\xi)\,\|\,\hat\nu(\cdot\mid\xi)\big),
\]
where $\mathrm{kl}$ is the divergence between two Bernoulli distributions and the second term is zero for $\eta=0$.

\begin{theorem}[Approximate class and noise]
\label{thm:weaker}
Let $\omega<\infty$ and $\gamma\ge0$, and suppose that some $\bar\pi\in\bar\Pi$ satisfies $\pi^\star(a\mid\xi)\le e^\gamma\,\bar\pi(a\mid\xi)$ for all $a$ and $\xi$.
Then the output $\hat\pi$ satisfies
\[
  \mathbb E\,D(\pi^\star,\hat\pi)\le240\,\min\big\{L\hat\Lambda,\ \alpha\hat\Lambda+\beta\sqrt{\hat\Lambda}\big\}
  \qquad\text{with}\qquad
  \hat\Lambda=2\,\frac{\log|\bar\Pi|}{n}+H\gamma+2H\omega ,
\]
where $L$, $\alpha$, and $\beta$ are the coefficients of Lemmas~\ref{lem:one-history} and~\ref{lem:trajectory} for the noise level $\hat\eta$.
The bound with $L$ requires that $\hat\nu$ is $\kappa$-dominated by $\pi^\star$ and $\pi$ for every $\pi\in\bar\Pi$ and some $\kappa<\infty$, and $L$ is taken with this $\kappa$.
\end{theorem}

The error $\omega$ enters $\hat\Lambda$ as $2H\omega$, so for $\hat\eta=\eta$ the part of $\beta\sqrt{\hat\Lambda}$ that comes from $\omega$ is of order $H\sqrt{\eta\omega}/(1-\eta)$.
Two pairs of expert policy and corruption distribution that give the same labels show that no learner avoids this order.

\begin{proposition}
\label{prop:weaker-lower}
Let $\eta\in(0,1)$, $\rho=(1-\eta)/\eta$, $H\ge1$, and $0<u\le\min\{1,1/(2\sqrt2\,\rho)\}$.
Consider the process that visits one state with three actions at each of its $H$ steps, the policies $\pi_1=(u,1-u,0)$ and $\pi_2=(0,1-u,u)$ at every step, and the corruption distributions $\nu_1=(\frac12,0,\frac12)$ and $\nu_2=(\frac12+\rho u,0,\frac12-\rho u)$.
A learner receives $\bar\Pi=\{\pi_1,\pi_2\}$, $\hat\eta=\eta$, and $\hat\nu=\nu_2$.
These beliefs are exact if $(\pi^\star,\nu)=(\pi_2,\nu_2)$, and $\omega$ denotes their error if $(\pi^\star,\nu)=(\pi_1,\nu_1)$.
For every $n$, the output of every learner satisfies
\[
  \max_{(\pi^\star,\nu)\in\{(\pi_1,\nu_1),(\pi_2,\nu_2)\}}\mathbb E\,D(\pi^\star,\hat\pi)
  \ge\frac{1-e^{-1}}8\,\min\Big\{1,\ \frac{H\sqrt{\eta\,\omega}}{1-\eta}\Big\}.
\]
\end{proposition}

%% file: section/6_conclusion.tex
\section{Discussion and Conclusion}
\label{sec:conclusion}

We determined the number of episodes that online imitation learning needs when the expert makes mistakes.
Up to constant factors, it equals the noiseless rate $\log|\Pi|/\varepsilon$ times the price $\mathcal P_\varepsilon$, in expectation and with high probability, and one algorithm attains it.
In reward, the price is $\mathcal P_1$, which does not grow with the accuracy.
The main tool is a comparison inequality, by which two stochastic policies that agree with the expert on each other's trajectories behave like the expert over the whole task.
Neither the frequency of the mistakes nor the horizon alone decides the price.
Frequent mistakes always raise it through $\eta$, but rare mistakes on actions that the candidates rarely play can cost more.
The horizon matters only when such mistakes hide small differences at many steps, and without mistakes it does not matter.
An expert should therefore be judged by what its mistakes hide rather than by its error rate.

This view applies when a large language model teaches a smaller one on the outputs of the smaller one \citep{agarwal2024onpolicy}.
In this setting, the feedback of large teachers on the final answers of a student often contradicts the correctness of these answers \citep{ding2026does}.
Language models put small probabilities on many tokens, so a mistake of the teacher can look like a rare choice of the student, and the price can then grow with the length of the output.
If the teacher reveals its full distribution over the tokens and the kind of its mistakes is known, the student can remove the noise.
If the noise model is known and only sampled tokens are available, Algorithm~\ref{alg:main} suggests generating each output with one fixed student and scoring its tokens with the noisy version of the student.
The lower bounds and the comparison inequality hold for every learner and every policy, hence also for neural networks, whereas the upper bound concerns exact weights over a class and not training by gradient descent.

Three questions remain open.
First, Algorithm~\ref{alg:main} is efficient for classes that choose their behavior separately in different situations, but whether an efficient algorithm reaches the optimal rate for classes that tie these choices together is open.
Second, the learner knows the noise, and an approximate model costs a loss that grows with the horizon (Theorem~\ref{thm:weaker}).
For a deterministic expert, \citet[Theorem~9]{sriraman2026behavior} succeed without a model of the noise if the noise level has a known bound and the noise leaves a margin, and it is open which information plays this role for a stochastic expert.
Third, the class contains the expert.
Otherwise, a natural goal is an error within a constant factor of the smallest error in the class, which \citet{liu2026reverse} reach when the learner observes the full action distribution of the expert, and which is open for one sampled action per history, even without noise.

%% file: section/appendix_notation.tex
\section{Notation}
\label{app:notation}

Table~\ref{tab:notation} lists the symbols that appear in more than one part of the paper.

\begin{table}[htbp]
  \centering
  \small
  \renewcommand{\arraystretch}{0.98}
  \setlength{\tabcolsep}{4pt}
  \begin{tabular}{@{}lll@{}}
    \toprule
    Symbol & Meaning & Defined in \\
    \midrule
    $H$ & horizon, the number of steps in an episode & Sec.~\ref{sec:setup} \\
    $\xi_h$, $\tau$ & history before the action $a_h$, trajectory of an episode & Sec.~\ref{sec:setup} \\
    $\mathbb P^\pi$ & distribution of the trajectory under the policy $\pi$ & Sec.~\ref{sec:setup} \\
    $\pi^\star$, $\hat\pi$ & expert policy and output of the learner & Sec.~\ref{sec:setup} \\
    $\Pi$, $M$ & policy class and its size & Sec.~\ref{sec:setup}, Thm.~\ref{thm:noiseless} \\
    $\mathcal I(M,H,\eta,\kappa)$ & set of all instances with these parameters & Sec.~\ref{sec:lower} \\
    \midrule
    $\eta$, $\nu$, $\pi_\eta$ & noise level, corruption distribution, noisy version of $\pi$ & Eq.~\eqref{eq:noisy} \\
    $\kappa$ & domination parameter, with $\kappa=\infty$ for arbitrary noise & Def.~\ref{def:domination} \\
    $u$ & probability of the rare action in the three-action example & Sec.~\ref{sec:hiding} \\
    $L$ & loss factor under domination & Lem.~\ref{lem:one-history} \\
    $\alpha$, $\beta$, $c_0$ & coefficients for arbitrary noise, and $c_0=1-1/e$ & Lem.~\ref{lem:trajectory} \\
    $\mathcal P_\varepsilon$, $\mathcal P_1$ & price of noise, in Hellinger distance and in reward & Eq.~\eqref{eq:price}, Thm.~\ref{thm:reward} \\
    \midrule
    $D_{\mathsf H}^2(p,q)$ & squared Hellinger distance between two distributions & Sec.~\ref{sec:setup} \\
    $D(\pi,\pi')$ & squared Hellinger distance between $\mathbb P^\pi$ and $\mathbb P^{\pi'}$ & Sec.~\ref{sec:setup} \\
    $\mathrm{TV}(\pi,\pi')$ & total variation distance between $\mathbb P^\pi$ and $\mathbb P^{\pi'}$ & Sec.~\ref{sec:reward} \\
    $g(\pi'',\pi;\pi')$ & evidence, label distance of $\pi''$ and $\pi$ along $\pi'$ & Eq.~\eqref{eq:g} \\
    $d(\xi)$ & distance between $\pi^\star$ and $\pi$ at the history $\xi$ & Sec.~\ref{sec:comparison} \\
    \midrule
    $n$, $w_t$ & number of episodes, weights in round $t$ & Alg.~\ref{alg:main} \\
    $\Phi_t$, $\bar\Phi$ & average of $g(\pi^\star_\eta,\pi_\eta;\pi')$ over $\pi,\pi'\sim w_t$, mean over $t$ & Lem.~\ref{lem:potential}, App.~\ref{app:noise} \\
    \midrule
    $\varepsilon$, $\Delta$, $\delta$ & target errors and failure probability & Thm.~\ref{thm:noiseless}, Sec.~\ref{sec:reward}, Lem.~\ref{lem:potential} \\
    $n^\star$, $n^\star_{\mathrm{hp}}$ & optimal number of episodes & Def.~\ref{def:nstar}, Sec.~\ref{sec:lower} \\
    $K$ & universal constant in the upper bounds & Thm.~\ref{thm:upper} \\
    $H_0$, $k$ & steps at which two candidates differ, number of contexts & App.~\ref{app:instances} \\
    \midrule
    $\hat\eta$, $\hat\nu$, $\omega$ & believed noise and the error of this model & Sec.~\ref{sec:weaker} \\
    $\bar\Pi$, $\gamma$ & finite set that approximates the class and its precision & Sec.~\ref{sec:weaker} \\
    \midrule
    $\pi_\sharp$ & label distribution that an element $\pi$ predicts & App.~\ref{app:weights} \\
    $\mathcal E(\varepsilon,k)$, $\pi_\sigma$ & hard instance and its candidate policies & App.~\ref{app:instances} \\
    $N(\varepsilon,k)$ & number of episodes below which this instance stays hard & App.~\ref{app:instances} \\
    $\mathbb Q_\sigma$ & distribution of the learner's data and draws if $\pi^\star=\pi_\sigma$ & App.~\ref{app:instances} \\
    \bottomrule
  \end{tabular}
  \caption{Symbols and the places of their definitions.}
  \label{tab:notation}
\end{table}

%% file: section/appendix_proofs.tex
\section{Proofs}
\label{app:proofs}

The proofs follow the order of the main text, and we write $M=|\Pi|$.

\subsection{Weights}
\label{app:weights}

\paragraph{Efficient weights.}
Algorithm~\ref{alg:main} keeps a weight for every policy, but it does not have to compute these weights one by one if the class chooses the behavior in different situations separately.

\begin{proposition}[Efficient weights]
\label{prop:cells}
Let $\mathcal C_1,\dots,\mathcal C_J$ be a partition of the histories, and let $\Theta_1,\dots,\Theta_J$ be finite sets.
Suppose that $\Pi$ consists of distinct policies $\pi_\theta$, one for each $\theta\in\Theta_1\times\dots\times\Theta_J$, and that $\pi_\theta(\cdot\mid\xi)$ depends on $\theta$ only through $\theta_j$ if $\xi\in\mathcal C_j$.
Then the weights of Algorithm~\ref{alg:main} satisfy $w_t(\pi_\theta)=\prod_{j=1}^Jw_{t,j}(\theta_j)$, where $w_{1,j}$ is uniform on $\Theta_j$ and
\[
  w_{t+1,j}(\theta_j)\propto w_{t,j}(\theta_j)\prod_{h:\,\xi_h\in\mathcal C_j}\sqrt{\pi_{\theta,\eta}(a'_h\mid\xi_h)} .
\]
If it takes constant time to find the cell of a history, to compute a probability, and to draw an action, then Algorithm~\ref{alg:main} runs in time $O\big(nH\max_j|\Theta_j|+\sum_j|\Theta_j|\big)$, and its output $\hat\pi$ needs time $O\big(H(\max_j|\Theta_j|+\log n)\big)$ for each episode.
\end{proposition}

The class has $\prod_j|\Theta_j|$ elements, which is exponential in the number of cells, whereas the running time depends only on the sizes of the single sets.

\begin{proof}[Proof of Proposition~\ref{prop:cells}]
Since the policies $\pi_\theta$ are distinct, the uniform distribution on $\Pi$ is the product of the uniform distributions on $\Theta_1,\dots,\Theta_J$.
If $w_t$ is a product, then the update gives
\begin{align*}
  w_{t+1}(\pi_\theta)
  &\propto\prod_{j=1}^Jw_{t,j}(\theta_j)\cdot\prod_{h=1}^H\sqrt{\pi_{\theta,\eta}(a'_h\mid\xi_h)} \\
  &=\prod_{j=1}^J\bigg[w_{t,j}(\theta_j)\prod_{h:\,\xi_h\in\mathcal C_j}\sqrt{\pi_{\theta,\eta}(a'_h\mid\xi_h)}\bigg],
\end{align*}
and the $j$-th bracket depends on $\theta$ only through $\theta_j$.
By induction, $w_t$ is a product for every $t$.

To roll out $\pi_t\sim w_t$, the learner draws $\theta_j\sim w_{t,j}$ when the episode first visits the cell $\mathcal C_j$ and keeps this value until the episode ends.
An episode visits at most $H$ cells, and each of its $H$ labels changes the weights of one cell, so one round takes time $O(H\max_j|\Theta_j|)$.
The initial weights take time $O(\sum_j|\Theta_j|)$.

To run the output $\hat\pi$, the learner stores after every round the new weights of each cell that the round has changed, which does not change the order of the running time.
At the start of an episode it draws $T$.
When the episode first visits the cell $\mathcal C_j$, a binary search over the rounds that changed this cell finds $w_{T,j}$ in time $O(\log n)$, and the learner draws $\theta_j\sim w_{T,j}$ and keeps this value until the episode ends.
\end{proof}

The next lemma covers Lemma~\ref{lem:potential} and Theorem~\ref{thm:weaker}.
The learner runs Algorithm~\ref{alg:main} on a finite set $\bar\Pi$ whose elements $\pi$ predict labels from distributions $\pi_\sharp(\cdot\mid\xi)$, and $\pi_\sharp$ is defined in the same way for every other policy.
The weight of $\pi$ is multiplied by $\prod_h\sqrt{\pi_\sharp(a'_h\mid\xi_h)}$, and the learner rolls out the policy of a random element.
In Theorem~\ref{thm:weaker}, $\pi_\sharp=(1-\hat\eta)\pi+\hat\eta\hat\nu$.
Let $\mathcal F_{t-1}$ contain everything that the learner observes and draws before round $t$.

\begin{lemma}
\label{lem:general-weights}
Let $\Phi_t$ be the average of $g(\pi^\star_\eta,\pi_\sharp;\pi')$ over independent draws $\pi$ and $\pi'$ from $w_t$.
If some $\bar\pi\in\bar\Pi$ satisfies $\mathrm{KL}(\pi^\star_\eta\,\|\,\bar\pi_\sharp)\le\lambda<\infty$ at every history, then
\[
  \frac1n\sum_{t=1}^n\mathbb E\,\Phi_t\le\frac{\log|\bar\Pi|}{n}+\frac{H\lambda}2 .
\]
\end{lemma}

\begin{proof}
Let
\[
  r_t(\pi)=\prod_{h=1}^H\sqrt{\frac{\pi_\sharp(a'_h\mid\xi_h)}{\pi^\star_\eta(a'_h\mid\xi_h)}}
  \qquad\text{and}\qquad
  Z_t=\sum_{\pi\in\bar\Pi}w_t(\pi)\,r_t(\pi).
\]
The denominators are positive with probability one, and so is $r_t(\bar\pi)$, because $\lambda<\infty$.
Hence $w_t(\bar\pi)>0$ and $Z_t>0$ for every $t$.

\emph{Step 1. The weight of $\bar\pi$.}
The update gives $w_{t+1}(\bar\pi)=w_t(\bar\pi)\,r_t(\bar\pi)/Z_t$.
Since $w_1(\bar\pi)=1/|\bar\Pi|$ and $w_{n+1}(\bar\pi)\le1$,
\begin{equation}
  \label{eq:app-sum}
  \sum_{t=1}^n\log\frac1{Z_t}\le\log|\bar\Pi|+\sum_{t=1}^n\log\frac1{r_t(\bar\pi)} .
\end{equation}
Given $\mathcal F_{t-1}$ and the trajectory, the labels are independent draws from $\pi^\star_\eta$, so $\mathbb E[\log(1/r_t(\bar\pi))\mid\mathcal F_{t-1}]\le\frac{H\lambda}2$.

\emph{Step 2. The conditional mean of $Z_t$.}
The learner rolls out $\pi'\sim w_t$, and therefore
\begin{align}
  \mathbb E[Z_t\mid\mathcal F_{t-1}]
  &=\sum_{\pi,\pi'}w_t(\pi)\,w_t(\pi')\,\mathbb E_{\mathbb P^{\pi'}}\bigg[\prod_{h=1}^H\sum_a\sqrt{\pi^\star_\eta(a\mid\xi_h)\,\pi_\sharp(a\mid\xi_h)}\,\bigg] \notag\\
  &=1-\Phi_t . \label{eq:app-mean}
\end{align}
Since $Z_t>0$, we have $\Phi_t<1$.

\emph{Step 3. Combination.}
By~\eqref{eq:app-mean}, Jensen's inequality, and~\eqref{eq:app-sum},
\begin{align*}
  \sum_{t=1}^n\mathbb E\,\Phi_t
  &\le\sum_{t=1}^n\mathbb E\big[-\log(1-\Phi_t)\big] \\
  &=\sum_{t=1}^n\mathbb E\big[-\log\mathbb E[Z_t\mid\mathcal F_{t-1}]\big] \\
  &\le\mathbb E\bigg[\sum_{t=1}^n\log\frac1{Z_t}\bigg] \\
  &\le\log|\bar\Pi|+\frac{nH\lambda}2 .
\end{align*}
\end{proof}

\begin{proof}[Proof of Lemma~\ref{lem:potential}]
Lemma~\ref{lem:general-weights} with $\bar\Pi=\Pi$, $\bar\pi=\pi^\star$, $\pi_\sharp=\pi_\eta$, and $\lambda=0$ gives part~(a).

For part~(b), we use $Z_t$ from the proof of Lemma~\ref{lem:general-weights}.
Since $r_t(\pi^\star)=1$, the update gives
\begin{equation}
  \label{eq:app-product}
  \prod_{t=1}^nZ_t=\frac{w_1(\pi^\star)}{w_{n+1}(\pi^\star)}\ge\frac1M .
\end{equation}
Let $V_n=\prod_{t=1}^nZ_t/(1-\Phi_t)$.
By~\eqref{eq:app-mean}, $\mathbb E\,V_n=1$, so Markov's inequality gives $\Pr(V_n\ge1/\delta)\le\delta$.
If $V_n<1/\delta$, then~\eqref{eq:app-product} yields
\begin{align*}
  \sum_{t=1}^n\Phi_t
  &\le-\log\prod_{t=1}^n(1-\Phi_t) \\
  &=\log V_n-\log\prod_{t=1}^nZ_t \\
  &<\log\frac1\delta+\log M .
\end{align*}
\end{proof}

\subsection{Imitating a Noiseless Expert}
\label{app:noiseless}

\begin{proof}[Proof of the lower bound in Theorem~\ref{thm:noiseless}]
For $\eta=0$, we have $N_{\mathrm I}=0$, so the instance of Appendix~\ref{app:instances} uses construction (II), which satisfies the domination condition for every $\kappa\ge0$.
With $k=\lfloor\log_2M\rfloor\ge\frac{\log M}{2\log2}$,
\[
  N(\varepsilon,k)
  =\frac{3k}{256\,\varepsilon}
  \ge\frac{3}{512\log2}\cdot\frac{\log M}{\varepsilon}
  >\frac1{120}\cdot\frac{\log M}{\varepsilon}.
\]
By Lemma~\ref{lem:lower}, no learner reaches the expected error $\varepsilon$ with $n\le\frac1{120}\cdot\frac{\log M}{\varepsilon}$ rounds.
\end{proof}

\subsection{Noise and the Upper Bound}
\label{app:noise}

\paragraph{The example with three actions.}
In the example of Section~\ref{sec:hiding}, the noisy policies agree on $a_2$ and exchange the probabilities $x=(1-\eta)u+\eta\kappa u$ and $y=\eta\kappa u$ of $a_1$ and $a_3$.
Therefore
\[
  D_{\mathsf H}^2(\pi^\star_\eta,\pi_\eta)
  =(\sqrt x-\sqrt y)^2
  =\frac{(x-y)^2}{(\sqrt x+\sqrt y)^2}
  =\frac{(1-\eta)^2\,u}{\big(\sqrt{1-\eta+\eta\kappa}+\sqrt{\eta\kappa}\big)^2} ,
\]
which is~\eqref{eq:masking}.

\begin{proof}[Proof of Lemma~\ref{lem:one-history}]
Let $v_a=p_a+q_a$ and $r_a=\frac12(\sqrt{p_a}-\sqrt{q_a})^2$, so that $d=\sum_ar_a$ and $(p_a-q_a)^2=2r_a(\sqrt{p_a}+\sqrt{q_a})^2\ge2r_av_a$.
Then
\begin{align}
  d_\eta
  &=\frac12\sum_a\frac{(1-\eta)^2(p_a-q_a)^2}{(\sqrt{p_{\eta,a}}+\sqrt{q_{\eta,a}})^2} \notag\\
  &\ge\frac{(1-\eta)^2}{4}\sum_a\frac{(p_a-q_a)^2}{(1-\eta)v_a+2\eta\nu_a} \label{eq:noisy-square}\\
  &\ge\frac{(1-\eta)^2}{2}\sum_a\frac{r_av_a}{(1-\eta)v_a+2\eta\nu_a}. \label{eq:noisy-lower}
\end{align}
For part~(a), each denominator in~\eqref{eq:noisy-lower} is at most $(1-\eta+2\eta\kappa)v_a$, and therefore $d_\eta\ge d/L$.
For part~(b), the function $v\mapsto v/((1-\eta)v+2\eta\nu_a)$ is nondecreasing and $v_a\ge2r_a$, so
\begin{align*}
  d_\eta
  &\ge\frac{(1-\eta)^2}{2}\sum_a\frac{r_a^2}{(1-\eta)r_a+\eta\nu_a} \\
  &\ge\frac{(1-\eta)^2}{2}\cdot\frac{\big(\sum_ar_a\big)^2}{\sum_a\big((1-\eta)r_a+\eta\nu_a\big)} \\
  &\ge\frac{(1-\eta)^2d^2}{2\big((1-\eta)d+\eta\big)}
\end{align*}
by the Cauchy--Schwarz inequality.
Hence $X=(1-\eta)d$ satisfies $X^2\le2d_\eta X+2\eta d_\eta$, which implies $X\le2d_\eta+\sqrt{2\eta d_\eta}$.
\end{proof}

\begin{proof}[Proof of Lemma~\ref{lem:trajectory}]
Fix a trajectory of $\pi'$, and let $d_h$ and $d_{\eta,h}$ be the quantities $d$ and $d_\eta$ of Lemma~\ref{lem:one-history} for $\pi^\star$ and $\pi$ at step $h$.
Let $F=1-\prod_h(1-d_h)$ and $F_\eta=1-\prod_h(1-d_{\eta,h})$.
By~\eqref{eq:g-product}, their expectations over the trajectory are $g(\pi^\star,\pi;\pi')$ and $g(\pi^\star_\eta,\pi_\eta;\pi')$.

For part~(a), it suffices to show $F\le LF_\eta$, and we use induction on $H$.
Let $A$ and $B$ denote $F$ and $F_\eta$ for the first $H-1$ steps, so that $A\le LB$.
If $L\,d_{\eta,H}\ge1$ or $LB\ge1$, then $LF_\eta\ge1\ge F$.
Otherwise, since $L\ge1$,
\begin{align*}
  F
  &=d_H+A-d_HA \\
  &\le L\,d_{\eta,H}+LB-L^2d_{\eta,H}B \\
  &\le L\,(d_{\eta,H}+B-d_{\eta,H}B)
  =LF_\eta .
\end{align*}

For part~(b), let $\bar d=\sum_hd_{\eta,h}$, so that $F_\eta\ge1-e^{-\bar d}$.
If $\bar d>1$, then $F_\eta\ge c_0$ and $\alpha F_\eta>1\ge F$.
If $\bar d\le1$, then $\bar d\le F_\eta/c_0$ by concavity, and Lemma~\ref{lem:one-history} gives
\begin{align*}
  F
  &\le\sum_{h=1}^Hd_h \\
  &\le\frac{1}{1-\eta}\sum_{h=1}^H\Big(2d_{\eta,h}+\sqrt{2\eta d_{\eta,h}}\Big) \\
  &\le\frac{2\bar d+\sqrt{2\eta H\bar d}}{1-\eta} \\
  &\le\alpha\,F_\eta+\beta\sqrt{F_\eta}.
\end{align*}
The claim follows from Jensen's inequality for the square root.
\end{proof}

\begin{proof}[Proof of Theorem~\ref{thm:upper}]
Let $\bar\Phi=\frac1n\sum_{t=1}^n\Phi_t$.
We insert Lemma~\ref{lem:trajectory} into~\eqref{eq:round} and the result into~\eqref{eq:output}.
With Jensen's inequality for the square root, we obtain with probability one
\begin{equation}
  \label{eq:upper-min}
  D(\pi^\star,\hat\pi)\le240\,\min\big\{L\,\bar\Phi,\ \alpha\,\bar\Phi+\beta\sqrt{\bar\Phi}\big\},
\end{equation}
where $L=\infty$ if $\kappa=\infty$.
Since $\mathbb E\,\bar\Phi\le\log|\Pi|/n$ by Lemma~\ref{lem:potential}, another application of Jensen's inequality bounds the expected error by the right-hand side of~\eqref{eq:upper-min} with $\Lambda=\log|\Pi|/n$ in place of $\bar\Phi$.
If $\kappa\le H/\varepsilon$, then $L\le4\mathcal P_\varepsilon$, and this bound is at most $\varepsilon$ for $K\ge960$.
If $\kappa>H/\varepsilon$, then $\alpha\le2\mathcal P_\varepsilon/c_0$ and $\beta^2\le2\mathcal P_\varepsilon\,\varepsilon/c_0$, and each of the two terms $240\,\alpha\Lambda$ and $240\,\beta\sqrt\Lambda$ is at most $\varepsilon/2$ for $K=8\cdot240^2/c_0$.
\end{proof}

\begin{proof}[Proof of the upper bounds in Theorem~\ref{thm:characterization}]
Theorem~\ref{thm:upper} gives part~(a).
For part~(b), let $\Lambda=\log(|\Pi|/\delta)/n$.
By part~(b) of Lemma~\ref{lem:potential}, $\bar\Phi\le\Lambda$ with probability at least $1-\delta$.
The right-hand side of~\eqref{eq:upper-min} increases with $\bar\Phi$, and the proof of Theorem~\ref{thm:upper} shows that it is at most $\varepsilon$ at $\bar\Phi=\Lambda$ whenever $n\ge K\,\mathcal P_\varepsilon\log(|\Pi|/\delta)/\varepsilon$.
This argument holds for all $\varepsilon,\delta\in(0,1]$.
\end{proof}

\subsection{Hard Instances}
\label{app:instances}

The lower bounds allow a learner that knows everything except $\pi^\star$.
It may randomize, choose its actions in any way, and output any policy.
At step $h$ it observes $\xi_h$, then receives the label $a'_h$, and then chooses $a_h$.
Given everything that it has observed before, the label has the distribution $\pi^\star_\eta(\cdot\mid\xi_h)$.
A learner that receives the labels only after the episode is a special case, because it can ignore the labels until then.

\paragraph{States and policies.}
Fix $H$, $\eta$, $\kappa$, and $M$, and let $\varepsilon\in(0,1/64]$, $k\ge1$ with $2^k\le M$, and $\bar k=\lceil\log_2M\rceil$.
The instance $\mathcal E(\varepsilon,k)$ has the following components.
\begin{itemize}
  \item The visited states are $(c,h)$ for $c\in\{1,\dots,k\}$ and $h\in\{1,\dots,H\}$.
  An episode starts in $(c,1)$ for a uniformly random context $c$ and moves from $(c,h)$ to $(c,h+1)$ after every action.
  \item The states $z_1,\dots,z_{\bar k}$ have probability zero at the start, and no transition leads to them.
  They only serve to reach $|\Pi|=M$.
  \item Two base policies $\pi^+$ and $\pi^-$ act on the first $H_0\le H$ steps, where we choose $H_0$ below.
  At every state $(c,h)$ with $h>H_0$, all policies play $a_2$ and $\nu$ plays $a_4$.
  \item For $\sigma\in\{+,-\}^k$ and $v\in\{a_1,a_2\}^{\bar k}$, the policy $\pi_{\sigma,v}$ follows $\pi^{\sigma_c}$ in context $c$ and plays $v_i$ in $z_i$, where $\nu$ plays $a_4$.
  \item The policy class $\Pi$ contains the $2^k$ policies $\pi_\sigma=\pi_{\sigma,(a_2,\dots,a_2)}$ and $M-2^k$ further policies $\pi_{\sigma,v}$.
\end{itemize}

\paragraph{Base policies.}
We use one of two constructions, which we write as distributions on $(a_1,a_2,a_3,a_4)$.
No policy in $\Pi$ plays $a_4$.
Construction (I) requires $\eta>0$ and $\kappa>0$ and uses $\kappa_0=\min\big(\kappa,\frac{H}{32\varepsilon}\big)$, $H_0=\lceil32\varepsilon\kappa_0\rceil$, and $u=\frac{16\varepsilon}{H_0}$.
Construction (II) uses $H_0=1$ and $\zeta^2=4\varepsilon-16\varepsilon^2$.
The distributions are
\begin{align*}
  \text{(I)}\quad \pi^+&=(u,\,1-u,\,0,\,0), & \pi^-&=(0,\,1-u,\,u,\,0), & \nu&=(\kappa_0u,\,0,\,\kappa_0u,\,1-2\kappa_0u), \\
  \text{(II)}\quad \pi^+&=\big(\tfrac12+\zeta,\,\tfrac12-\zeta,\,0,\,0\big), & \pi^-&=\big(\tfrac12-\zeta,\,\tfrac12+\zeta,\,0,\,0\big), & \nu&=(0,\,0,\,0,\,1).
\end{align*}
Since $\kappa_0u=\frac{16\varepsilon\kappa_0}{H_0}\le\frac12$, $u\le\frac14$, and $\zeta\le\frac14$, these are distributions.
Let
\[
  N_{\mathrm I}=\frac{k\,\eta\kappa_0}{32\,\varepsilon(1-\eta)^2},\qquad
  N_{\mathrm{II}}=\frac{3k}{256\,\varepsilon(1-\eta)},\qquad
  N(\varepsilon,k)=\max\{N_{\mathrm I},N_{\mathrm{II}}\}.
\]
The instance uses construction (I) if $N_{\mathrm I}\ge N_{\mathrm{II}}$ and construction (II) otherwise, in particular for $\eta=0$ or $\kappa=0$.
Since $\kappa_0\ge\frac1{32}\min(\kappa,H/\varepsilon)$,
\begin{align}
  N(\varepsilon,k)
  &\ge\frac{N_{\mathrm I}+N_{\mathrm{II}}}{2} \notag\\
  &\ge\frac{k}{\varepsilon(1-\eta)^2}\Big(\frac{\eta\min(\kappa,H/\varepsilon)}{2048}+\frac{3(1-\eta)}{512}\Big) \notag\\
  &>\frac{k}{2048}\cdot\frac{\mathcal P_\varepsilon}{\varepsilon}. \label{eq:app-size}
\end{align}

\paragraph{Domination.}
The noise $\nu$ is $\kappa$-dominated by $\Pi$ for every choice of $\pi^\star\in\Pi$.
Let $p$ and $p'$ be the distributions of two policies in $\Pi$ at the same state, possibly with $p=p'$, and let $p_a+p'_a>0$, so that $a\ne a_4$.
The condition requires $\nu_a\le\kappa(p_a+p'_a)$.
It can fail only if $\nu_a>0$, which leaves the actions $a_1$ and $a_3$ in construction (I).
There, one of the two policies plays $a$ with probability $u$, and $\kappa(p_a+p'_a)\ge\kappa u\ge\kappa_0u=\nu_a$.

The lower bounds use only two properties of $\mathcal E(\varepsilon,k)$.
For an output $\hat\pi$, let $D_c(\pm)$ be the squared Hellinger distance between the distributions of the action sequences of $\pi^\pm$ and $\hat\pi$ in context $c$.

\begin{lemma}[Separation]
\label{lem:separation}
Every $\hat\pi$ and every $\sigma\in\{+,-\}^k$ satisfy
\[
  D(\pi_\sigma,\hat\pi)=\frac1k\sum_{c=1}^kD_c(\sigma_c)
  \qquad\text{and}\qquad
  D_c(+)+D_c(-)\ge4\varepsilon .
\]
\end{lemma}

\begin{proof}
The context is part of the trajectory and is uniform under every policy, which gives the first claim.
Let $D_\pm$ be the squared Hellinger distance between the action sequences of $\pi^+$ and $\pi^-$.
In the two constructions,
\begin{align*}
  \text{(I)}\quad D_\pm&=1-(1-u)^{H_0}\ge1-e^{-H_0u}=1-e^{-16\varepsilon}\ge8\varepsilon, \\
  \text{(II)}\quad D_\pm&=1-\sqrt{1-4\zeta^2}=1-(1-8\varepsilon)=8\varepsilon .
\end{align*}
The triangle inequality for the Hellinger distance then gives
\[
  8\varepsilon\le D_\pm\le\Big(\sqrt{D_c(+)}+\sqrt{D_c(-)}\Big)^2\le2\big(D_c(+)+D_c(-)\big). 
\]
\end{proof}

\begin{lemma}[Information]
\label{lem:information}
Let $\mathbb Q_\sigma$ be the distribution of everything that a learner observes and draws in $n$ rounds if $\pi^\star=\pi_\sigma$.
If $\sigma$ and $\sigma'$ differ in exactly one coordinate, then
\[
  \mathrm{KL}(\mathbb Q_\sigma\,\|\,\mathbb Q_{\sigma'})\le\frac{n}{2N(\varepsilon,k)} .
\]
\end{lemma}

\begin{proof}
Let $c$ be the coordinate in which $\sigma$ and $\sigma'$ differ, and let $c_t$ be the context of round $t$.
Given the past, the contexts, the states, and the random choices of the learner have the same conditional distributions under $\mathbb Q_\sigma$ and $\mathbb Q_{\sigma'}$.
Only the labels at the states $(c,h)$ with $h\le H_0$ differ.
With $\mathrm{KL}_1=\mathrm{KL}(\pi^{\sigma_c}_\eta\,\|\,\pi^{\sigma'_c}_\eta)$, the chain rule gives
\[
  \mathrm{KL}(\mathbb Q_\sigma\,\|\,\mathbb Q_{\sigma'})
  =\mathbb E_{\mathbb Q_\sigma}\bigg[\sum_{t=1}^n\mathbf 1\{c_t=c\}\bigg]\cdot H_0\,\mathrm{KL}_1
  =\frac nk\,H_0\,\mathrm{KL}_1 .
\]
In construction (I), the two noisy policies exchange the probabilities $(1-\eta)u+\eta\kappa_0u$ and $\eta\kappa_0u$ of $a_1$ and $a_3$, so
\begin{align*}
  H_0\,\mathrm{KL}_1
  &=H_0(1-\eta)u\,\log\Big(1+\frac{1-\eta}{\eta\kappa_0}\Big) \\
  &\le\frac{(1-\eta)^2H_0u}{\eta\kappa_0}
  =\frac{16\,\varepsilon(1-\eta)^2}{\eta\kappa_0}
  =\frac{k}{2N_{\mathrm I}} .
\end{align*}
In construction (II), the noise deletes a label with probability $\eta$ and leaves it unchanged otherwise.
Since $\log\frac{1+x}{1-x}\le\frac{2x}{1-x^2}$ for $x\in[0,1)$,
\begin{align*}
  H_0\,\mathrm{KL}_1
  &=(1-\eta)\,2\zeta\,\log\frac{1+2\zeta}{1-2\zeta} \\
  &\le(1-\eta)\,\frac{8\zeta^2}{1-4\zeta^2}
  \le\frac{32}{3}(1-\eta)\zeta^2
  \le\frac{128}{3}(1-\eta)\varepsilon
  =\frac{k}{2N_{\mathrm{II}}} .
\end{align*}
\end{proof}

\subsection{Lower Bounds}
\label{app:lower}

Both lower bounds for the expected error follow from one statement about the hard instances.

\begin{lemma}
\label{lem:lower}
Let $\varepsilon\in(0,1/64]$ and $k=\lfloor\log_2M\rfloor$.
On $\mathcal E(\varepsilon,k)$, every learner with $n<N(\varepsilon,k)$ rounds satisfies $\max_{\pi^\star\in\Pi}\mathbb E\,D(\pi^\star,\hat\pi)>\varepsilon$.
\end{lemma}

\begin{proof}
Let $\sigma$ and $\sigma'$ differ only in coordinate $c$.
By Lemma~\ref{lem:information} and Pinsker's inequality,
\[
  \mathrm{TV}(\mathbb Q_\sigma,\mathbb Q_{\sigma'})
  \le\sqrt{\tfrac12\,\mathrm{KL}(\mathbb Q_\sigma\,\|\,\mathbb Q_{\sigma'})}
  \le\sqrt{\frac{n}{4N(\varepsilon,k)}}<\frac12 .
\]
Since $\{\sigma_c,\sigma'_c\}=\{+,-\}$, Lemma~\ref{lem:separation} gives
\begin{align*}
  \mathbb E_{\mathbb Q_\sigma}D_c(\sigma_c)+\mathbb E_{\mathbb Q_{\sigma'}}D_c(\sigma'_c)
  &\ge\int\big(D_c(+)+D_c(-)\big)\,\min(d\mathbb Q_\sigma,d\mathbb Q_{\sigma'}) \\
  &\ge4\varepsilon\,\big(1-\mathrm{TV}(\mathbb Q_\sigma,\mathbb Q_{\sigma'})\big) \\
  &>2\varepsilon .
\end{align*}
For each $c$, the vectors $\sigma$ form $2^{k-1}$ such pairs \citep{assouad1983deux}.
Therefore
\begin{align*}
  \max_{\pi^\star\in\Pi}\mathbb E\,D(\pi^\star,\hat\pi)
  &\ge\frac1{2^k}\sum_\sigma\mathbb E_{\mathbb Q_\sigma}D(\pi_\sigma,\hat\pi) \\
  &=\frac1k\sum_{c=1}^k\frac1{2^k}\sum_\sigma\mathbb E_{\mathbb Q_\sigma}D_c(\sigma_c) \\
  &>\varepsilon .
\end{align*}
\end{proof}

\begin{proof}[Proof of the lower bound in Theorem~\ref{thm:characterization}~(a)]
For the lower bound, let $k=\lfloor\log_2M\rfloor\ge\frac{\log M}{2\log2}$.
By~\eqref{eq:app-size}, every $n\le\frac1{3000}\,\mathcal P_\varepsilon\,\frac{\log M}{\varepsilon}$ satisfies
\[
  n\le\frac{2\log2}{3000}\cdot k\,\frac{\mathcal P_\varepsilon}{\varepsilon}
  <\frac{k}{2048}\cdot\frac{\mathcal P_\varepsilon}{\varepsilon}
  <N(\varepsilon,k).
\]
By Lemma~\ref{lem:lower}, no learner reaches the expected error $\varepsilon$ with so few rounds on every instance in $\mathcal I(M,H,\eta,\kappa)$.
The lemma covers learners that know the Markov decision process and see each label before they act.
\end{proof}

\begin{proof}[Proof of the lower bound in Theorem~\ref{thm:characterization}~(b)]
Suppose that a learner satisfies $\Pr(D(\pi^\star,\hat\pi)>\varepsilon)\le\delta$ after $n$ rounds on every instance in $\mathcal I(M,H,\eta,\kappa)$.

\emph{Step 1. The term $\log M$.}
We use $\mathcal E(4\varepsilon,k)$ with $k=\lfloor\log_2M\rfloor$, and we suppose that $n\le\frac14N(4\varepsilon,k)$.
If $\sigma$ and $\sigma'$ differ in one coordinate, then
\[
  \mathrm{TV}(\mathbb Q_\sigma,\mathbb Q_{\sigma'})\le\sqrt{\frac{n}{4N(4\varepsilon,k)}}\le\frac14 .
\]
Let $\hat\sigma_c$ be the sign with the smaller value of $D_c(\pm)$, and let $X=\frac1k\sum_c\mathbf 1\{\hat\sigma_c\ne\sigma_c\}$.
If $\hat\sigma_c\ne\sigma_c$, then $D_c(\sigma_c)$ is the larger of the two values.
By Lemma~\ref{lem:separation} for $4\varepsilon$,
\begin{align}
  D(\pi_\sigma,\hat\pi)
  &\ge\frac1k\sum_{c=1}^k\mathbf 1\{\hat\sigma_c\ne\sigma_c\}\,\frac{D_c(+)+D_c(-)}{2} \notag\\
  &\ge8\varepsilon X . \label{eq:app-decode}
\end{align}
For $\sigma$ and $\sigma'$ that differ only in coordinate $c$,
\[
  \mathbb Q_\sigma(\hat\sigma_c\ne\sigma_c)+\mathbb Q_{\sigma'}(\hat\sigma_c\ne\sigma'_c)
  \ge1-\mathrm{TV}(\mathbb Q_\sigma,\mathbb Q_{\sigma'})\ge\frac34 .
\]
The average of $\mathbb E_{\mathbb Q_\sigma}X$ over $\sigma$ is therefore at least $\frac38$.
For some $\sigma$, since $X\le1$,
\[
  \frac38\le\mathbb E_{\mathbb Q_\sigma}X\le\frac18+\frac78\,\mathbb Q_\sigma\Big(X>\frac18\Big),
\]
and~\eqref{eq:app-decode} yields
\[
  \mathbb Q_\sigma\big(D(\pi_\sigma,\hat\pi)>\varepsilon\big)\ge\mathbb Q_\sigma\Big(X>\frac18\Big)\ge\frac27>\frac1{16}\ge\delta .
\]
This contradicts the guarantee of the learner.
Hence, by~\eqref{eq:app-size} and $\mathcal P_{4\varepsilon}\ge\frac14\mathcal P_\varepsilon$,
\begin{align}
  n&>\frac14N(4\varepsilon,k) \notag\\
  &\ge\frac14\cdot\frac{k}{2048}\cdot\frac{\mathcal P_{4\varepsilon}}{4\varepsilon} \notag\\
  &\ge\frac{k}{131072}\cdot\frac{\mathcal P_\varepsilon}{\varepsilon}
  \ge\frac{\log M}{200000}\cdot\frac{\mathcal P_\varepsilon}{\varepsilon}. \label{eq:app-logM}
\end{align}

\emph{Step 2. The term $\log(1/\delta)$.}
We use $\mathcal E(\varepsilon,1)$ with the two policies $\pi_+$ and $\pi_-$.
By Lemma~\ref{lem:separation}, $D(\pi_+,\hat\pi)+D(\pi_-,\hat\pi)\ge4\varepsilon$, so the event $\mathcal A=\{D(\pi_+,\hat\pi)>\varepsilon\}$ satisfies $\mathcal A^{\mathsf c}\subseteq\{D(\pi_-,\hat\pi)>\varepsilon\}$.
The guarantee of the learner, the Bretagnolle--Huber inequality \citep{bretagnolle1979estimation}, and Lemma~\ref{lem:information} give
\begin{align*}
  2\delta
  &\ge\mathbb Q_+(\mathcal A)+\mathbb Q_-(\mathcal A^{\mathsf c}) \\
  &\ge\frac12\exp\big(-\mathrm{KL}(\mathbb Q_+\,\|\,\mathbb Q_-)\big) \\
  &\ge\frac12\exp\Big(-\frac{n}{2N(\varepsilon,1)}\Big).
\end{align*}
We solve for $n$ and use~\eqref{eq:app-size} and $4\delta\le\sqrt\delta$,
\begin{align}
  n&\ge2N(\varepsilon,1)\,\log\frac1{4\delta} \notag\\
  &\ge\frac{\mathcal P_\varepsilon}{1024\,\varepsilon}\cdot\frac12\log\frac1\delta
  =\frac{\log(1/\delta)}{2048}\cdot\frac{\mathcal P_\varepsilon}{\varepsilon}. \label{eq:app-logdelta}
\end{align}

\emph{Step 3. Combination.}
The average of~\eqref{eq:app-logM} and~\eqref{eq:app-logdelta} gives
\[
  n\ge\frac{1}{400000}\cdot\frac{\mathcal P_\varepsilon}{\varepsilon}\Big(\log M+\log\frac1\delta\Big)
  =\frac{1}{400000}\,\mathcal P_\varepsilon\,\frac{\log(M/\delta)}{\varepsilon}.
\]
\end{proof}

\subsection{The Price in Reward}
\label{app:reward}

\paragraph{Reward and error.}
Let $r(\tau)\in[0,R]$ be the total reward of the trajectory $\tau$.
Since $|r(\tau)-R/2|\le R/2$, all policies $\pi$ and $\pi'$ satisfy
\[
  \big|\mathbb E_{\mathbb P^{\pi}}r-\mathbb E_{\mathbb P^{\pi'}}r\big|
  =\Big|\sum_\tau\Big(r(\tau)-\frac R2\Big)\big(\mathbb P^{\pi}(\tau)-\mathbb P^{\pi'}(\tau)\big)\Big|
  \le R\,\mathrm{TV}(\pi,\pi') ,
\]
with equality if $r(\tau)=R$ for $\mathbb P^\pi(\tau)>\mathbb P^{\pi'}(\tau)$ and $r(\tau)=0$ otherwise.
By the Cauchy--Schwarz inequality and $(\sqrt x+\sqrt y)^2\le2(x+y)$,
\[
  \mathrm{TV}(\pi,\pi')
  =\frac12\sum_\tau\Big|\sqrt{\mathbb P^{\pi}(\tau)}-\sqrt{\mathbb P^{\pi'}(\tau)}\Big|\Big(\sqrt{\mathbb P^{\pi}(\tau)}+\sqrt{\mathbb P^{\pi'}(\tau)}\Big)
  \le\sqrt{2D(\pi,\pi')} .
\]

\paragraph{The policy between the expert and a candidate.}
Let $d_\eta(\xi)$ be the squared Hellinger distance between $\pi^\star_\eta(\cdot\mid\xi)$ and $\pi_\eta(\cdot\mid\xi)$.

\begin{lemma}
\label{lem:between}
For all policies $\pi^\star$ and $\pi$ there is a policy $\pi^\circ$ such that at every history $\xi$
\[
  D_{\mathsf H}^2\big(\pi^\star(\cdot\mid\xi),\pi^\circ(\cdot\mid\xi)\big)\le\frac{60\,d_\eta(\xi)}{1-\eta}
  \qquad\text{and}\qquad
  \mathrm{TV}\big(\pi^\circ(\cdot\mid\xi),\pi(\cdot\mid\xi)\big)\le\frac{4\sqrt{\eta\,d_\eta(\xi)}}{1-\eta} .
\]
\end{lemma}

\begin{proof}
Fix a history, omit it from the notation, and let $s$ and $p$ be the action distributions of $\pi^\star$ and $\pi$.
Let $A_2$ contain the actions with $2\eta\nu_a>(1-\eta)(s_a+p_a)$, and let $A_1$ contain the others.
By~\eqref{eq:noisy-square},
\[
  d_\eta\ge\frac{(1-\eta)^2}{4}\sum_a\frac{(s_a-p_a)^2}{(1-\eta)(s_a+p_a)+2\eta\nu_a} .
\]
The denominator is at most $2(1-\eta)(s_a+p_a)$ on $A_1$ and at most $4\eta\nu_a$ on $A_2$.
With $(\sqrt{s_a}-\sqrt{p_a})^2\le\frac{(s_a-p_a)^2}{s_a+p_a}$ and the Cauchy--Schwarz inequality, this gives
\begin{equation}
  \label{eq:app-split}
  \rho:=\frac12\sum_{a\in A_1}\big(\sqrt{s_a}-\sqrt{p_a}\big)^2\le\frac{4d_\eta}{1-\eta}
  \qquad\text{and}\qquad
  \sum_{a\in A_2}|s_a-p_a|\le\frac{4\sqrt{\eta\,d_\eta}}{1-\eta} .
\end{equation}
Let $e=\sum_{a\in A_2}(s_a-p_a)$.

\emph{Case $e\ge-\frac34$.}
Let $\pi^\circ$ play $a$ with probability $\frac{p_a}{1+e}$ on $A_1$ and $\frac{s_a}{1+e}$ on $A_2$.
These probabilities add up to one.
Since $\sum_{A_1}\sqrt{s_ap_a}=\frac12\sum_{A_1}(s_a+p_a)-\rho$,
\[
  D_{\mathsf H}^2(\pi^\star,\pi^\circ)
  =1-\frac{1}{\sqrt{1+e}}\bigg(\sum_{a\in A_1}\sqrt{s_ap_a}+\sum_{a\in A_2}s_a\bigg)
  =1-\frac{1+\frac e2-\rho}{\sqrt{1+e}}
  \le\frac{\rho}{\sqrt{1+e}}\le2\rho ,
\]
where we used $\sqrt{1+e}\le1+\frac e2$.
Moreover, $\mathrm{TV}(\pi^\circ,\pi)\le\frac12\sum_{A_2}|s_a-p_a|+\frac{|e|}2\le\sum_{A_2}|s_a-p_a|$.
Both claims follow from~\eqref{eq:app-split}.

\emph{Case $e<-\frac34$.}
Let $\pi^\circ=\pi$ at this history.
Then $\sum_{A_1}s_a>\frac34$ and $\sum_{A_1}p_a<\frac14$, so $\rho\ge\frac12\big(\sqrt{3/4}-\sqrt{1/4}\big)^2>\frac1{15}$ by the Cauchy--Schwarz inequality, and $D_{\mathsf H}^2(\pi^\star,\pi^\circ)\le1\le15\rho\le\frac{60d_\eta}{1-\eta}$.
\end{proof}

\paragraph{A comparison inequality for the total variation distance.}
For a trajectory, let
\[
  U_h=\sum_{j\le h}D_{\mathsf H}^2\big(\pi^\star(\cdot\mid\xi_j),\pi^\circ(\cdot\mid\xi_j)\big)
  \qquad\text{and}\qquad
  T_h=\sum_{j\le h}\mathrm{TV}\big(\pi^\circ(\cdot\mid\xi_j),\pi(\cdot\mid\xi_j)\big) .
\]

\begin{proposition}
\label{prop:tv}
All policies $\pi^\star$, $\pi$, $\pi'$, and $\pi^\circ$ satisfy, with $G=g(\pi^\star,\pi;\pi')+g(\pi^\star,\pi';\pi)$,
\[
  \mathrm{TV}(\pi^\star,\pi)\le\sqrt{192\,\mathbb E_{\mathbb P^{\pi'}}\big[1-e^{-U_H}\big]}+\frac{28}3\,\mathbb E_{\mathbb P^{\pi'}}\big[1-e^{-T_H}\big]+304\,G .
\]
\end{proposition}

\begin{proof}
Let $x(\xi)$, $y(\xi)$, and $z(\xi)$ be the probabilities that $\pi$, $\pi'$, and $\pi^\circ$ reach $\xi$.
In this proof, complete trajectories count as histories.

\emph{Step 1. From $\pi^\circ$ to $\pi$.}
Run $\pi^\circ$ and $\pi$ together and let their actions agree as often as possible.
At a common history $\xi_h$, they separate with probability $\mathrm{TV}(\pi^\circ(\cdot\mid\xi_h),\pi(\cdot\mid\xi_h))$, and the common history has at most the probability $x(\xi_h)$.
Either the two runs separate before $T_h$ reaches a threshold $\vartheta$, or $\pi$ reaches the threshold.
With an exponential $\vartheta$ of mean one, the calculation in Step~4 of the proof of Proposition~\ref{prop:candidates} gives $\mathrm{TV}(\pi^\circ,\pi)\le2\,\mathbb E_{\mathbb P^\pi}[1-e^{-T_H}]$.
Since $P\le2Q+2(\sqrt P-\sqrt Q)^2$, every $f$ with values in $[0,1]$ satisfies $\mathbb E_{\mathbb P^\pi}f\le2\,\mathbb E_{\mathbb P^{\pi'}}f+4D(\pi,\pi')$.
With Proposition~\ref{prop:candidates},
\begin{equation}
  \label{eq:app-tau}
  \mathrm{TV}(\pi^\circ,\pi)\le t_0:=4\,\mathbb E_{\mathbb P^{\pi'}}\big[1-e^{-T_H}\big]+48\,G .
\end{equation}

\emph{Step 2. Histories with a bad ratio.}
Let $\Gamma$ contain the first history $\xi$ of each trajectory with $z(\xi)>4x(\xi)$ or $x(\xi)>4y(\xi)$.
On the part $\Gamma_1$ with $z>4x$, we have $z-x\ge\frac34z$, and on the remaining part $\Gamma_2$, we have $z\le4x$ and $(\sqrt x-\sqrt y)^2\ge\frac x4$.
Therefore
\begin{align}
  \sum_{\xi\in\Gamma}z(\xi)
  &\le\frac43\sum_{\xi\in\Gamma_1}\big(z(\xi)-x(\xi)\big)+16\sum_{\xi\in\Gamma_2}\Big(\sqrt{x(\xi)}-\sqrt{y(\xi)}\Big)^2 \notag\\
  &\le\frac43\,\mathrm{TV}(\pi^\circ,\pi)+32\,D(\pi,\pi') \notag\\
  &\le\frac43\,t_0+192\,G . \notag
\end{align}

\emph{Step 3. From $\pi^\star$ to $\pi^\circ$.}
Stop every trajectory when it reaches $\Gamma$, and let $\mathrm{TV}_\Gamma$ and $D_\Gamma$ be the distances between the distributions of the stopped trajectories under $\pi^\star$ and $\pi^\circ$.
Let $\Gamma'$ contain the first history with $U_h\ge\vartheta$ of every trajectory that has not reached $\Gamma$ by then.
We use Steps~1 and~2 of the proof of Proposition~\ref{prop:candidates} for the policies $\pi^\star$ and $\pi^\circ$ and the stopped trajectories, and $\ell(\xi)\le2\,m\,D_{\mathsf H}^2(\pi^\star(\cdot\mid\xi),\pi^\circ(\cdot\mid\xi))$ from Step~3, where $m\le2z(\xi)$ is the harmonic mean of the probabilities of $\xi$ under $\pi^\star$ and $\pi^\circ$.
A history that neither belongs to $\Gamma$ nor extends an element of $\Gamma$ satisfies $z\le4x\le16y$, so
\begin{align*}
  D_\Gamma
  &\le4\sum_{\xi\text{ before }\Gamma\cup\Gamma'}z(\xi)\,D_{\mathsf H}^2\big(\pi^\star(\cdot\mid\xi),\pi^\circ(\cdot\mid\xi)\big)+2\sum_{\xi\in\Gamma'}z(\xi) \\
  &\le16\,\bigg(4\,\mathbb E_{\mathbb P^{\pi'}}\bigg[\sum_{h=1}^H(U_h-U_{h-1})\,\mathbf 1\{U_h<\vartheta\}\bigg]+2\,\mathbb P^{\pi'}(U_H\ge\vartheta)\bigg) .
\end{align*}
The average over an exponential $\vartheta$ with mean one gives $D_\Gamma\le96\,\mathbb E_{\mathbb P^{\pi'}}[1-e^{-U_H}]$.
Trajectories that avoid $\Gamma$ are not affected by the stopping.
The extensions of a history $\xi\in\Gamma$ add at most $z(\xi)$ to the total variation distance, because the positive part of the difference of the probabilities under $\pi^\circ$ and $\pi^\star$ adds up to at most $z(\xi)$.
Therefore
\[
  \mathrm{TV}(\pi^\star,\pi^\circ)
  \le\mathrm{TV}_\Gamma+\sum_{\xi\in\Gamma}z(\xi)
  \le\sqrt{2D_\Gamma}+\frac43\,t_0+192\,G .
\]
We add~\eqref{eq:app-tau} and use $\frac73t_0+192\,G=\frac{28}3\,\mathbb E_{\mathbb P^{\pi'}}[1-e^{-T_H}]+304\,G$.
\end{proof}

\begin{proof}[Proof of Theorem~\ref{thm:reward}~(a)]
\emph{Case $\kappa\le H$.}
By~\eqref{eq:upper-min} and $L\le4\mathcal P_1$, with probability one
$\mathrm{TV}(\pi^\star,\hat\pi)^2\le2D(\pi^\star,\hat\pi)\le480\,L\,\bar\Phi\le1920\,\mathcal P_1\,\bar\Phi$.

\emph{Case $\kappa>H$.}
Then $\mathcal P_1=(1-\eta+\eta H)/(1-\eta)^2$.
Fix a round $t$, let $\pi$ and $\pi'$ be independent draws from $w_t$, and let $\pi^\circ$ be the policy of Lemma~\ref{lem:between} for $\pi^\star$ and $\pi$.
We claim that
\begin{equation}
  \label{eq:app-tvround}
  \sum_{\pi\in\Pi}w_t(\pi)\,\mathrm{TV}(\pi^\star,\pi)\le2337\,\sqrt{\mathcal P_1\,\Phi_t} .
\end{equation}
If $\mathcal P_1\Phi_t>1$, there is nothing to prove, so let $\mathcal P_1\Phi_t\le1$.
Along a trajectory, let $\bar d=\sum_hd_\eta(\xi_h)$ and $F_\eta=1-\prod_h(1-d_\eta(\xi_h))\ge1-e^{-\bar d}$.
Since $1-e^{-cv}\le c(1-e^{-v})$ for $c\ge1$, Lemma~\ref{lem:between} gives $1-e^{-U_H}\le\frac{60}{1-\eta}\,F_\eta$.
If $\bar d>1$, then $1\le F_\eta/c_0$, and if $\bar d\le1$, then $\bar d\le F_\eta/c_0$ and $T_H\le\frac4{1-\eta}\sqrt{\eta H\bar d}$ by the Cauchy--Schwarz inequality.
In both cases, $1-e^{-T_H}\le\frac{F_\eta}{c_0}+\frac4{1-\eta}\sqrt{\eta HF_\eta/c_0}$.
The average of $F_\eta$ over the trajectories of $\pi'$ and over $\pi$ and $\pi'$ is $\Phi_t$.
We insert these bounds and Lemma~\ref{lem:trajectory}~(b) into Proposition~\ref{prop:tv} and use Jensen's inequality,
\begin{align*}
  \sum_{\pi\in\Pi}w_t(\pi)\,\mathrm{TV}(\pi^\star,\pi)
  &\le\sqrt{\frac{11520\,\Phi_t}{1-\eta}}+\frac{28}{3}\bigg(\frac{\Phi_t}{c_0}+\frac4{1-\eta}\sqrt{\frac{\eta H\Phi_t}{c_0}}\bigg)+608\,\Big(\alpha\Phi_t+\beta\sqrt{\Phi_t}\Big) \\
  &\le\frac{2046\,\sqrt{(1-\eta)\Phi_t}+1129\,\sqrt{\eta H\Phi_t}}{1-\eta} \\
  &\le2337\,\sqrt{\mathcal P_1\,\Phi_t} .
\end{align*}
The second inequality uses $\frac{\Phi_t}{1-\eta}\le\mathcal P_1\Phi_t\le1$ and therefore $\Phi_t\le\frac{\Phi_t}{1-\eta}\le\sqrt{\frac{\Phi_t}{1-\eta}}$, and the last one is the Cauchy--Schwarz inequality.
This proves~\eqref{eq:app-tvround}.

The total variation distance is convex, so~\eqref{eq:output} holds for it as well.
With Jensen's inequality, $\mathrm{TV}(\pi^\star,\hat\pi)\le2337\sqrt{\mathcal P_1\bar\Phi}$ with probability one.

\emph{Conclusion.}
In both cases $\mathrm{TV}(\pi^\star,\hat\pi)^2\le6\cdot10^6\,\mathcal P_1\,\bar\Phi$, and the two parts of Lemma~\ref{lem:potential}, with Jensen's inequality for the first one, give the claim and the statement with high probability in Section~\ref{sec:reward}.
\end{proof}

\begin{proof}[Proof of Theorem~\ref{thm:reward}~(b)]
We use the states and policies of Appendix~\ref{app:instances} with $k=\lfloor\log_2M\rfloor$ and other base policies.
Let $\kappa_0=\min(\kappa,H)$ and $\gamma=8\Delta\le\frac12$.
For $\kappa_0\ge1$, let $H_0=\lfloor\kappa_0\rfloor$, and for $\kappa_0<1$, let $H_0=1$.
The distributions on $(a_1,a_2,a_3,a_4)$ are
\begin{align*}
  \kappa_0\ge1:\quad\pi^\pm&=\Big(\frac{1\pm\gamma}{2\kappa_0},\,1-\frac1{\kappa_0},\,\frac{1\mp\gamma}{2\kappa_0},\,0\Big), & \nu&=\big(\tfrac12,\,0,\,\tfrac12,\,0\big), \\
  \kappa_0<1:\quad\pi^\pm&=\Big(\frac{1\pm\gamma}{2},\,0,\,\frac{1\mp\gamma}{2},\,0\Big), & \nu&=\Big(\frac{\kappa_0}2,\,0,\,\frac{\kappa_0}2,\,1-\kappa_0\Big).
\end{align*}

\emph{Domination.}
Only $a_1$ and $a_3$ in the first $H_0$ steps need a check.
For any two policies $p$ and $p'$ of the class and $a\in\{a_1,a_3\}$, $p_a+p'_a\ge\frac{1-\gamma}{\max(\kappa_0,1)}\ge\frac1{2\max(\kappa_0,1)}$, and hence $\kappa(p_a+p'_a)\ge\nu_a$.

\emph{Separation.}
Consider the first action that is not $a_2$.
It exists within $H_0$ steps with probability at least $\frac12$, and it is then $a_1$ with probability $\frac{1\pm\gamma}2$.
The distributions of the action sequences of $\pi^+$ and $\pi^-$ therefore have a total variation distance of at least $\frac\gamma2=4\Delta$.

\emph{Information.}
The noisy versions of $\pi^+$ and $\pi^-$ differ by $\frac{(1-\eta)\gamma}{\max(\kappa_0,1)}$ at $a_1$ and $a_3$, where both have probability at least $\frac{1-\eta+\eta\kappa_0}{4\max(\kappa_0,1)}$.
By the $\chi^2$ bound on the Kullback--Leibler divergence, the $H_0\le\max(\kappa_0,1)$ labels of an episode contribute at most
\[
  2H_0\,\frac{(1-\eta)^2\gamma^2}{\max(\kappa_0,1)^2}\cdot\frac{4\max(\kappa_0,1)}{1-\eta+\eta\kappa_0}
  \le\frac{8(1-\eta)^2\gamma^2}{1-\eta+\eta\kappa_0}
  =\frac{512\,\Delta^2}{\mathcal P_1} .
\]

\emph{Conclusion.}
If $\sigma$ and $\sigma'$ differ in one coordinate, then $\mathrm{KL}(\mathbb Q_\sigma\,\|\,\mathbb Q_{\sigma'})\le\frac nk\cdot\frac{512\Delta^2}{\mathcal P_1}$, which is less than $\frac12$ for $n<\frac{k\,\mathcal P_1}{1024\,\Delta^2}$.
The argument of Lemma~\ref{lem:lower} with total variation distances in place of $D$ and $4\Delta$ in place of $4\varepsilon$ shows that the expected error then exceeds $\Delta$ for some expert.
Since $k\ge\frac{\log M}{2\log2}$ and $2048\log2<1500$, this covers all $n<\frac1{1500}\,\mathcal P_1\,\frac{\log M}{\Delta^2}$.
\end{proof}

\subsection{Approximate Knowledge of the Model}
\label{app:weaker}

\begin{proof}[Proof of Theorem~\ref{thm:weaker}]
Let $\pi$ and $\pi'$ be independent draws from $w_t$, and let $\hat g=g(\pi^\star_\sharp,\pi_\sharp;\pi')$ compare the labels that the learner expects from $\pi^\star$ and from $\pi$.
By~\eqref{eq:round} and Lemma~\ref{lem:trajectory} for $\hat\eta$ and $\hat\nu$,
\[
  \sum_{\pi\in\bar\Pi}w_t(\pi)\,D(\pi^\star,\pi)\le240\,\mathbb E_{\pi,\pi'\sim w_t}\,g(\pi^\star,\pi;\pi')\le240\,\mathbb E_{\pi,\pi'\sim w_t}\big[\alpha\,\hat g+\beta\sqrt{\hat g}\big],
\]
and $L\,\hat g$ can replace the term in brackets under the domination condition.
By~\eqref{eq:output} and Jensen's inequality for the square root, it remains to bound the average $\langle\hat g\rangle$ of $\hat g$ over the rounds, the data, and the draws $\pi,\pi'\sim w_t$ by $\hat\Lambda$.

Draw each label together with a hidden coin that shows whether it comes from the noise.
Dropping the coin cannot increase the divergence, so at every history
\begin{align}
  \mathrm{KL}(\pi^\star_\eta\,\|\,\bar\pi_\sharp)
  &\le\mathrm{kl}(\eta\,\|\,\hat\eta)+(1-\eta)\,\mathrm{KL}(\pi^\star\,\|\,\bar\pi)+\eta\,\mathrm{KL}(\nu\,\|\,\hat\nu) \notag\\
  &\le\gamma+\omega . \notag
\end{align}
With $\pi^\star$ in place of $\bar\pi$, the same argument gives $\mathrm{KL}(\pi^\star_\eta\,\|\,\pi^\star_\sharp)\le\omega$.

For fixed $\pi'$, the quantity $\sqrt{g(\cdot,\cdot\,;\pi')}$ is a Hellinger distance and satisfies the triangle inequality.
The squared Hellinger distance is at most half of the Kullback--Leibler divergence, so
\[
  \sqrt{\hat g}
  \le\sqrt{g(\pi^\star_\eta,\pi_\sharp;\pi')}+\sqrt{g(\pi^\star_\eta,\pi^\star_\sharp;\pi')}
  \le\sqrt{g(\pi^\star_\eta,\pi_\sharp;\pi')}+\sqrt{\tfrac12H\omega} .
\]
By Lemma~\ref{lem:general-weights} with $\lambda=\gamma+\omega$ and $(x+y)^2\le2x^2+2y^2$, we obtain
\begin{align*}
  \langle\hat g\rangle
  &\le\frac2n\sum_{t=1}^n\mathbb E\,\Phi_t+H\omega \\
  &\le2\,\frac{\log|\bar\Pi|}{n}+H(\gamma+\omega)+H\omega \\
  &=\hat\Lambda .
\end{align*}
\end{proof}

\begin{proof}[Proof of Proposition~\ref{prop:weaker-lower}]
Since $\eta\rho=1-\eta$, both noisy experts give the label distribution $\big(\frac\eta2+(1-\eta)u,\ (1-\eta)(1-u),\ \frac\eta2\big)$ at every history.
The transitions and the inputs of the learner are the same in both cases, so the data of the learner and the distribution of $\hat\pi$ are the same as well.
Since $\sqrt D$ satisfies the triangle inequality, every policy $\hat\pi$ satisfies $D(\pi_1,\hat\pi)+D(\pi_2,\hat\pi)\ge\frac12D(\pi_1,\pi_2)$, and therefore
\[
  \max_{i\in\{1,2\}}\mathbb E\,D(\pi_i,\hat\pi)\ge\frac14\,D(\pi_1,\pi_2).
\]
At every step, $\sum_a\sqrt{\pi_1(a)\,\pi_2(a)}=1-u$, so
\begin{align*}
  D(\pi_1,\pi_2)
  &=1-(1-u)^H \\
  &\ge1-e^{-Hu} \\
  &\ge(1-e^{-1})\min\{1,Hu\} .
\end{align*}
If $(\pi^\star,\nu)=(\pi_1,\nu_1)$, the belief $\hat\eta=\eta$ is exact.
With $x=4\rho^2u^2\le\frac12$ and $-\log(1-x)\le2x$,
\begin{align*}
  \omega
  &=\eta\,\mathrm{KL}(\nu_1\,\|\,\nu_2) \\
  &=-\frac\eta2\log(1-x) \\
  &\le4\eta\rho^2u^2 .
\end{align*}
Hence $u\ge\sqrt{\eta\omega}/(2(1-\eta))$, so $\min\{1,Hu\}\ge\frac12\min\{1,H\sqrt{\eta\omega}/(1-\eta)\}$, and the claim follows.
\end{proof}